\PassOptionsToPackage{numbers,square,sort}{natbib}
\PassOptionsToPackage{table,dvipsnames}{xcolor}
\documentclass[]{style/company_light} 

\usepackage[utf8]{inputenc}
\usepackage{hyperref}
\usepackage{url}
\usepackage{booktabs}
\usepackage{amsfonts}
\usepackage{amsmath}
\usepackage{nicefrac}
\usepackage{microtype}
\usepackage{graphicx}
\usepackage{float}
\usepackage{subcaption}
\usepackage{multirow}
\usepackage{enumerate}
\usepackage{enumitem}
\usepackage[most]{tcolorbox}
\usepackage{adjustbox}
\usepackage{array}
\usepackage{amssymb}
\usepackage{tabularx}
\usepackage{longtable}
\usepackage{listings}
\usepackage{needspace}

\makeatletter
\def\fps@figure{htbp}
\def\fps@table{htbp}
\makeatother

\newcommand{\compactfloatlayout}{%
  \renewcommand{\topfraction}{0.92}%
  \renewcommand{\bottomfraction}{0.88}%
  \renewcommand{\textfraction}{0.08}%
  \renewcommand{\floatpagefraction}{0.75}%
  \setcounter{topnumber}{3}%
  \setcounter{bottomnumber}{2}%
  \setcounter{totalnumber}{4}%
  \setlength{\textfloatsep}{10pt plus 2pt minus 2pt}%
  \setlength{\intextsep}{10pt plus 2pt minus 2pt}%
  \setlength{\floatsep}{8pt plus 2pt minus 2pt}%
  \interlinepenalty=0\relax
  \clubpenalty=10000\relax
  \widowpenalty=10000\relax
  \raggedbottom
}

\newcommand{\yes}{\textcolor{ForestGreen}{$\checkmark$}}
\newcommand{\no}{\textcolor{red}{$\times$}}
\newcommand{\partialyes}{\textcolor{orange}{$\triangle$}}
\newcommand{\modelcell}[3]{%
  \raisebox{-0.22\height}{\includegraphics[height=1.18em]{assets/model_logos/#1.png}}\hspace{0.45em}\textbf{#2}\hspace{0.38em}{\footnotesize\textcolor{black!48}{#3}}%
}
\newcommand{\rowsep}{\arrayrulecolor{black!12}\specialrule{0.35pt}{0pt}{0pt}\arrayrulecolor{black}}

\newtcolorbox{takeaway}[1][]{%
  enhanced,
  breakable,
  colback=brandbg,
  colframe=brandaccent,
  boxrule=0pt,
  leftrule=2.5pt,
  arc=2pt,
  left=8pt,
  right=8pt,
  top=5pt,
  bottom=5pt,
  fontupper=\small,
  #1
}

\title{FrontierCutBench: Benchmarking AI Agents for Professional Video Editing and Creation}

\author[\dagger,*,1,9]{Qingle Liu}
\author[*,1,9]{Chunyu Liu}
\author[*,9]{Wenyi Li}
\author[*,1,9]{Deyao Hong}
\author[*,1,9]{Yong Yan}
\author[3,6,9]{Kaicheng Yang}
\author[6]{Kaituo Feng}
\author[2,9]{Mingju Gao}
\author[1,9]{Zheng Jiang}
\author[9]{Yizhe Chi}
\author[1,9]{Youjie Zheng}
\author[5]{Zhikai Wang}
\author[4]{Jinxi Li}
\author[7]{Cheng Qian}
\author[8]{Shulin Tian}
\author[1]{Bingxiang He}
\author[1]{Xiangyang Wang}
\author[8]{Lang Feng}
\author[2]{Siqi Zhong}
\author[1]{Qiran Liu}
\author[\ddagger,9]{Calvin Xiao}
\author[\ddagger,1,9]{Kaisen Yang}
\author[\ddagger,1,9]{Huan-ang Gao}

\affiliation[1]{THU}
\affiliation[2]{PKU}
\affiliation[3]{SJTU}
\affiliation[4]{ZJU}
\affiliation[5]{SUSTech}
\affiliation[6]{CUHK}
\affiliation[7]{UIUC}
\affiliation[8]{NTU}
\affiliation[9]{Einsia.AI}

\contribution[*]{Equal Contribution}
\contribution[\dagger]{Project Lead}
\contribution[\ddagger]{Corresponding Authors}

\affillogo{%
  \includegraphics[height=0.72cm]{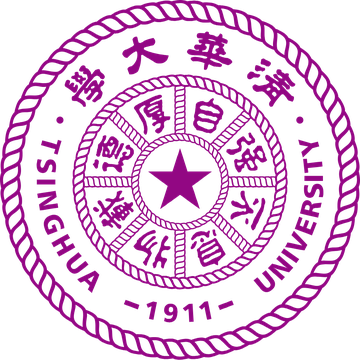}\hspace{0.42cm}%
  \includegraphics[height=0.72cm]{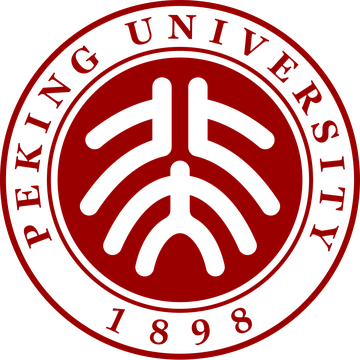}\hspace{0.42cm}%
  \includegraphics[height=0.72cm]{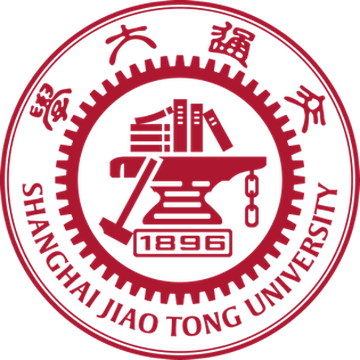}\hspace{0.42cm}%
  \includegraphics[height=0.72cm]{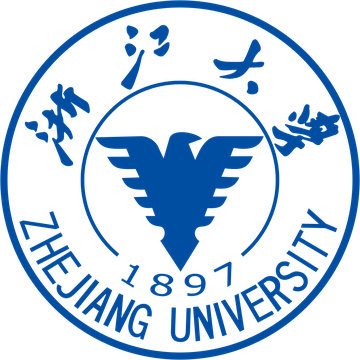}\hspace{0.42cm}%
  \includegraphics[height=0.72cm]{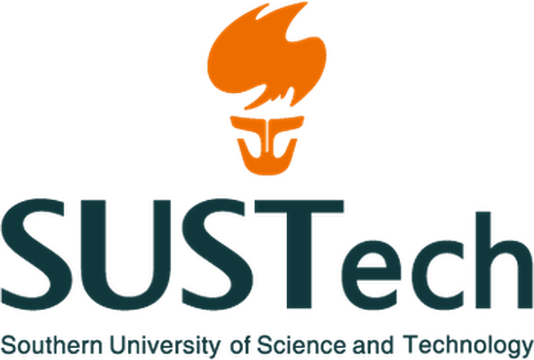}\hspace{0.42cm}%
  \includegraphics[height=0.72cm]{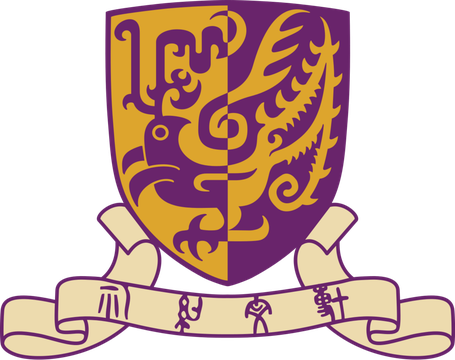}\hspace{0.42cm}%
  \includegraphics[height=0.72cm]{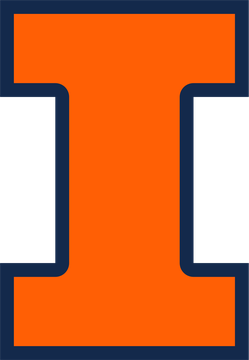}\hspace{0.42cm}%
  \includegraphics[height=0.72cm]{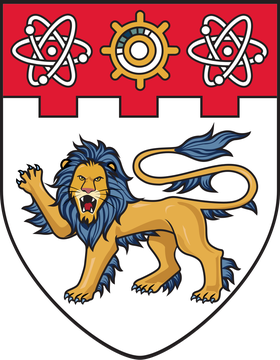}\hspace{0.42cm}%
  \includegraphics[height=0.72cm]{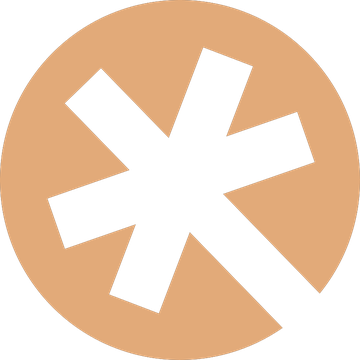}%
}

\abstract{%
Real-world video production requires an agent to close the entire loop: comprehend raw multimodal footage, plan cuts, invoke code or editing tools, and render a finished video. Existing benchmarks, however, isolate visual subtasks, short-clip diffusion edits, or text-only proxies. We introduce \textbf{FrontierCutBench}, an end-to-end benchmark of 225 real-world tasks across 9 categories spanning everyday post-production on short-to-long audiovisual footage alongside frontier \emph{Code2Video} and programmatic creation, with editable project delivery and an analyzable evaluation protocol. Tasks are organized into three tiers of ground-truth determinacy: \emph{Deterministic} tasks graded programmatically against exact targets (L1), \emph{Reference-Guided} tasks combining reference checks with independent defect deduction (L2), and \emph{Open-Ended} tasks evaluated through evidence-grounded rubrics calibrated to human judgment (L3). Across 13 evaluated agents, no system reaches 60/100 overall. Manus~2.0 ranks first overall, followed closely by GPT-6.3-astra and Gemini~4~Neon in the leading tier, with clear specialization across creative narrative editing (Manus~2.0), exact restoration and Code2Video synthesis (GPT-6.3-astra), and balanced cross-tier execution (Gemini~4~Neon). Across the vast majority of evaluated agents, programmatic video creation consistently outpaces real-footage post-production and long-horizon cutting, revealing fine-grained spatiotemporal precision and sustained narrative control as the decisive bottlenecks ahead.
}

\date{December 17, 2026}
\metadata[Homepage]{\url{https://lab.einsia.ai/frontiercutbench}}
\correspondence{\email{nana@einsia.ai}}

\begin{document}

\begingroup
\fontsize{9pt}{10.3pt}\selectfont
\patchcmd{\titlelist}{\fontsize{18pt}{21pt}\selectfont\baselineskip=21pt}{\fontsize{15pt}{17pt}\selectfont\baselineskip=17pt}{}{}
\patchcmd{\mymaketitle}{\setlength{\parskip}{0.5cm}}{\setlength{\parskip}{4pt}}{}{}
\patchcmd{\mymaketitle}{\vskip 0.5cm}{\vskip 4pt}{}{}
\maketitle
\endgroup

\enlargethispage{18pt}
\begin{figure}[!htb]
  \centering
  \includegraphics[width=\linewidth]{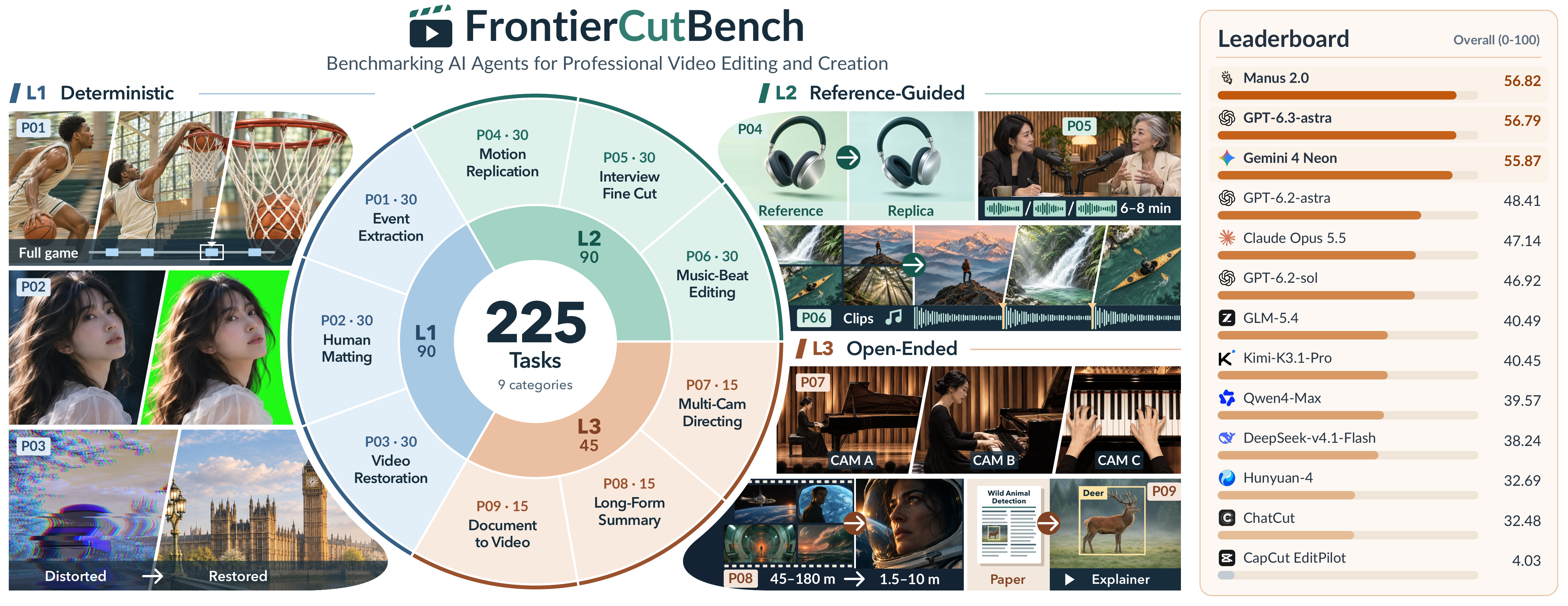}
  \captionsetup{font=small}
  \caption{FrontierCutBench spans 225 end-to-end tasks across nine categories and three ground-truth determinacy tiers (left), paired with the overall leaderboard across 13 evaluated autonomous agents (right, 9-category macro-average, 0--100).}
  \label{fig:overview}
\end{figure}
\FloatBarrier

\compactfloatlayout
\section{Introduction}
\label{sec:intro}

Video editing is one of the most demanding multimodal workflows in creative production. Turning raw camera feeds, hour-long interviews, music tracks, or technical documents into a finished film requires seamlessly uniting long-video comprehension~\cite{fu2025videomme,wu2024longvideobench,wang2024lvbench}, fine-grained audiovisual perception~\cite{ravi2024sam2,radford2023whisper,yang2025matanyone}, programmatic synthesis~\cite{chen2025code2video,tseng2024keyframer}, and iterative tool execution~\cite{yao2023react,wang2024codeact}. Recently, autonomous agents (including frontier coding and multimodal agents~\cite{wang2025openhands,xie2024osworld,lin2026frontier3dbench} as well as dedicated video-editing assistants~\cite{wang2024lave,xu2025filmagent,wu2025movieagent}) have begun operating directly over raw media, invoking video processing libraries, rendering engines, or editing software to produce finished cuts. Yet a central question remains unanswered: \emph{how capable are frontier agents at end-to-end video editing and creation?}

Existing benchmarks provide only a fragmented view. First, general video understanding benchmarks evaluate comprehension rather than creation: temporal grounding~\cite{caba2015activitynet,lei2021qvhighlights,yang2023vidchapters}, shot analysis~\cite{huang2020movienet,zhu2023autoshot,han2024shot2story}, and long-video question answering~\cite{li2024mvbench,zhou2024mlvu,fu2025videomme} score predicted timestamps or text answers without requiring a rendered video deliverable. Second, existing video editing benchmarks largely target short, single-clip pixel or style modifications by diffusion models~\cite{wu2023tgve,li2025five,liu2026v2vbench,jiang2025vace}, or focus narrowly on editing technique recognition~\cite{deng2026vebench}, rather than multi-step production over long footage with synchronized audio. Third, recent programmatic video benchmarks~\cite{chen2025code2video,chen2026code2videocompass,ma2026motiongraphicsbench,zhu2025paper2video} evaluate code-driven graphics or slide generation in isolation from footage-based editing. Consequently, no unified benchmark tests whether an agent can navigate the full spectrum of real-world editing workflows, combining long-video understanding, coding, multimodal processing, and tool calling, within a single analyzable evaluation protocol.

We introduce \textbf{FrontierCutBench}, a comprehensive end-to-end benchmark of 225 real-world tasks spanning 9 categories designed around three core pillars. First, it covers the breadth of everyday and professional video editing workflows: highlight extraction, dynamic human matting, local fault restoration, interview fine cutting, music-beat editing, multi-camera directing, and long-form summarization. Second, beyond traditional footage cutting, it incorporates frontier \emph{Code2Video} and programmatic video generation tasks, namely editable motion-graphics replication and document-to-video creation, directly probing an agent's capacity for controllable visual synthesis. Third, it evaluates every task end to end from raw multimodal inputs to finished video deliverables, coupling long-video understanding, code execution, multimodal perception, and tool orchestration under a transparent, analyzable protocol.

Because video editing spans tasks with fundamentally different degrees of specification, we organize FrontierCutBench into three tiers of ground-truth determinacy:
\begin{itemize}[leftmargin=1.5em,itemsep=3pt]
  \item \textbf{L1 $\cdot$ Deterministic (90 tasks).} Tasks with a unique, exact ground truth (event extraction, human matting, and video restoration), measured objectively against verified targets.
  \item \textbf{L2 $\cdot$ Reference-Guided (90 tasks).} Tasks that permit valid creative variation while anchored to partial references (motion-graphics replication, interview fine cutting, and music-beat editing), evaluated via reference checks and independent defect deductions.
  \item \textbf{L3 $\cdot$ Open-Ended (45 tasks).} Creative production tasks with no single canonical cut (multi-camera directing, long-form summarization, and document-to-video creation), evaluated through task-specific rubrics grounded in source evidence and validated against human judgment.
\end{itemize}

Evaluating 13 frontier agents on FrontierCutBench reveals three key findings. \textbf{First,} end-to-end video production remains highly challenging: no system reaches 60/100 overall, and seven of the thirteen score below 41/100. Manus~2.0 ranks first overall (56.82), followed closely by GPT-6.3-astra (56.79) and Gemini~4~Neon (55.87), forming a leading tier 7.5 points ahead of fourth-place GPT-6.2-astra with clear specialization: Manus~2.0 leads creative and narrative editing (L2/L3), GPT-6.3-astra dominates exact restoration and motion replication (L1/P04), and Gemini~4~Neon delivers balanced cross-tier performance while losing ground to execution timeouts on 12 tasks. \textbf{Second,} agent proficiency is sharply uneven across tasks: frontier systems excel at programmatic synthesis (up to 94.61 on motion replication and 63.87 on document-to-video), yet struggle on perception-heavy exact tasks such as event extraction (peaking at 37.51) and dynamic human matting (peaking at 48.41, with median 3\,px boundary IoU at 0.495 vs.\ 0.922 body IoU). \textbf{Third,} post-execution score loss is driven mainly by signal/collateral defects (75.8\% of applicable runs), temporal boundary errors (65.4\%), and narrative omissions (52.9\%), while on the API score--cost Pareto frontier, Gemini~4~Neon (\$5.43/task) and Claude Opus~5.5 (\$2.96/task) offer strong cost efficiency.

Our main contributions are threefold:
\begin{itemize}[leftmargin=1.5em,itemsep=3pt]
  \item \textbf{A comprehensive end-to-end benchmark for real-world video editing and creation.} FrontierCutBench brings 225 tasks across 9 categories, covering everyday cutting workflows alongside frontier Code2Video and programmatic generation tasks, into a unified benchmark spanning Deterministic (L1), Reference-Guided (L2), and Open-Ended (L3) tiers.
  \item \textbf{An analyzable, determinacy-matched evaluation protocol.} We pair objective programmatic metrics (L1), reference-anchored defect deductions (L2), and evidence-grounded editorial rubrics (L3) to score finished video deliverables rigorously across the full spectrum of verifiability, validated through human ranking alignment.
  \item \textbf{Systematic empirical diagnosis of frontier video agents.} Across 13 evaluated systems, we dissect performance by task category, orthogonal capability dimension, cost efficiency, and root-cause failure modes, identifying precise multimodal grounding and long-horizon editorial control as the primary frontiers for future agents.
\end{itemize}

\section{FrontierCutBench}
\label{sec:benchmark}

\subsection{Task Formulation}
\label{sec:formulation}

\begin{figure}[!htb]
  \centering
  \includegraphics[width=\linewidth]{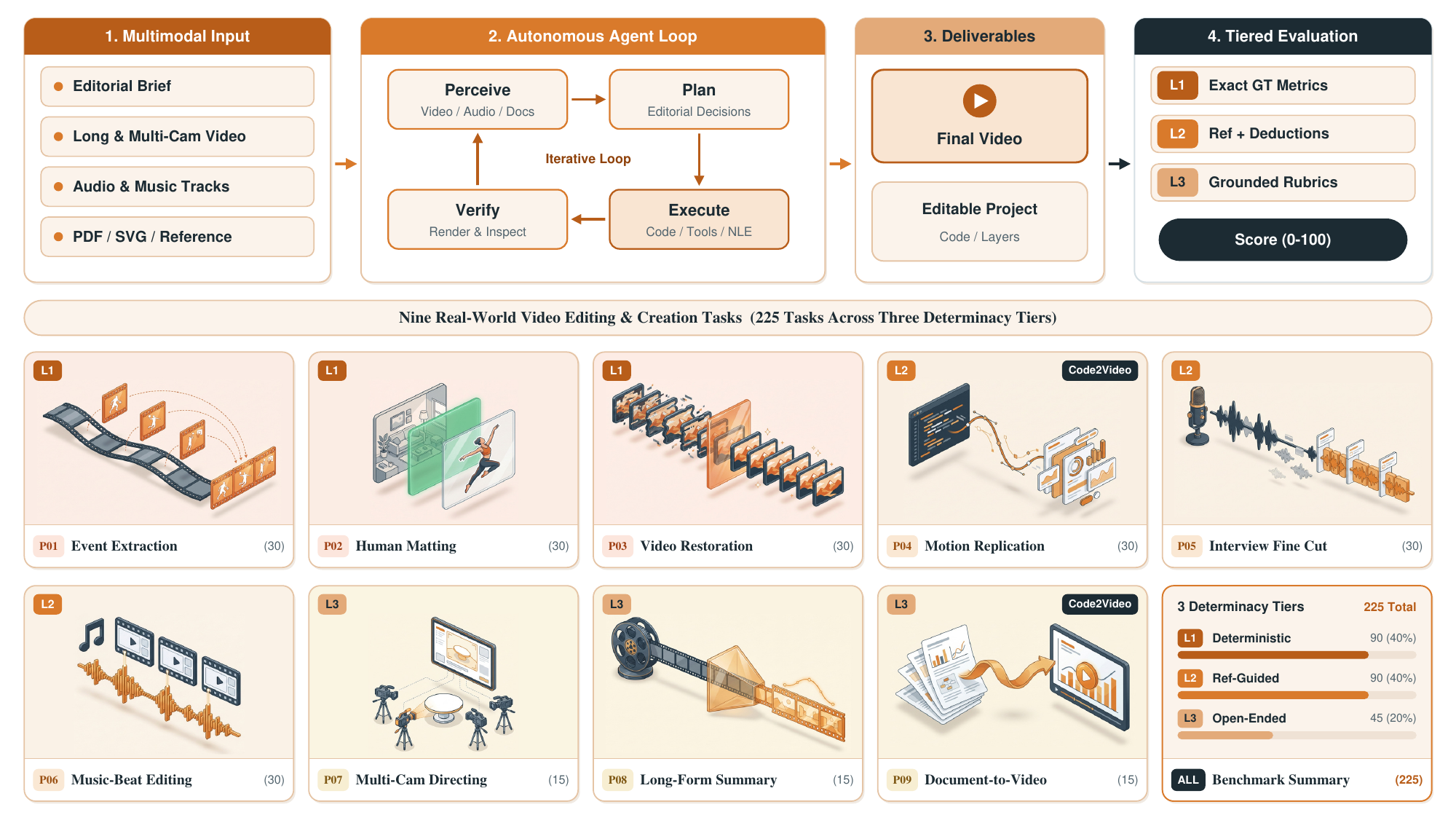}
  \caption{Overview of the FrontierCutBench workflow and task suite. Top: end-to-end execution loop from multimodal task inputs through an autonomous agent's perceive--plan--execute--verify cycle to finished video deliverables and tiered independent evaluation. Bottom: 225 tasks organized into 9 categories across three ground-truth determinacy tiers (L1 Deterministic, L2 Reference-Guided, and L3 Open-Ended), encompassing both everyday video editing and frontier Code2Video / generation tasks.}
  \label{fig:workflow}
\end{figure}

FrontierCutBench formulates end-to-end video editing and creation as an integrated, closed-loop workflow mirroring a human editor: comprehending raw multimodal inputs, planning editorial decisions, executing code or editing tools, and verifying rendered deliverables (Figure~\ref{fig:workflow}).

\paragraph{Input.}
Each task presents the agent with an isolated input package $x = (d, \mathcal{M}, a_0)$, where $d$ is a natural-language brief specifying editorial objectives and deliverable constraints, $\mathcal{M}$ is a read-only collection of raw multimodal source media (long-form video, multi-camera streams, synchronized audio or music tracks, or source documents), and $a_0$ denotes optional reference media or graphic components. All verifier-side ground truth, reference transcripts, beat annotations, and evaluation rubrics are strictly withheld from the agent environment.

\paragraph{Output.}
Operating inside an independent agent workspace, a system $\mathcal{A}$ maps the task input $x$ to a finished submission $y = \mathcal{A}(x)$. Every task requires a standalone, fully decodable video file satisfying the brief's editorial, temporal, and audio requirements, along with any task-specified auxiliary project artifacts. Because the interface constrains only inputs and deliverables, agents are free to combine long-video inspection, computer vision models, signal-processing scripts, programmatic rendering engines, or native editing tools.

\subsection{Benchmark Construction}
\label{sec:construction}

\subsubsection{Data Sources}
\label{sec:data_sources}

To evaluate editing under realistic production conditions rather than short synthetic clips, FrontierCutBench draws from diverse real-world and author-constructed multimodal media spanning long-form multi-domain recordings, synchronized multi-camera corpora~\cite{carletta2006ami,delatorre2008cmummac}, unedited interviews and documentaries, open-access scientific publications, structured creative briefs, and original instrumental music tracks. Across categories, source footage spans wide variation in duration, visual composition, motion complexity, language, and audio structure, while keeping clips derived from the same recording or event grouped to prevent leakage. Benchmark code is released under Apache-2.0, while source media assets retain their respective original licenses and copyrights; access to the full dataset is gated exclusively for non-commercial research evaluation, with prompt removal upon rightsholder request (Appendix~\ref{app:corpus}).

\subsubsection{Benchmark Composition}
\label{sec:composition}

\begin{table}[!htb]
  \caption{FrontierCutBench composition across three ground-truth determinacy tiers and 9 task categories (225 tasks total).}
  \label{tab:composition}
  \centering
  \small
  \begin{tabularx}{\linewidth}{@{}l r >{\raggedright\arraybackslash}p{0.26\linewidth} >{\raggedright\arraybackslash}X@{}}
    \toprule
    \textbf{Task category} & \textbf{Tasks} & \textbf{Input media} & \textbf{Editorial objective} \\
    \midrule
    \multicolumn{4}{@{}l}{\textbf{L1 $\cdot$ Deterministic (90 tasks)}} \\
    P01 Event Extraction & 30 & Long video + event spec & Locate all true target events (setup, action, outcome) with original audio; exclude replays. \\
    P02 Human Matting & 30 & Dynamic human video & Isolate the target person onto pure chroma green, removing background, props, and overlays. \\
    P03 Video Restoration & 30 & Locally damaged video & Detect and repair mixed spatial/temporal faults with zero harm to healthy frames or audio. \\
    \midrule
    \multicolumn{4}{@{}l}{\textbf{L2 $\cdot$ Reference-Guided (90 tasks)}} \\
    P04 Motion Replication & 30 & Reference clip + assets & Reconstruct layout, typography, motion, and transitions as an independent editable project. \\
    P05 Interview Fine Cut & 30 & Long interview + 3 topics & Cut a structured highlight with question cards, keeping required claims, qualifiers, and original voice. \\
    P06 Music-Beat Editing & 30 & Raw clip pool + music WAV & Edit footage to the intact music track, aligning cuts and in-shot motion to beats and phrases. \\
    \midrule
    \multicolumn{4}{@{}l}{\textbf{L3 $\cdot$ Open-Ended (45 tasks)}} \\
    P07 Multi-Cam Directing & 15 & 3--5 cameras + program audio & Direct motivated camera switches synchronized to continuous program audio without time jumps. \\
    P08 Long-Form Summary & 15 & Feature film / doc / lecture & Condense hour-long footage into a faithful narrative arc preserving causal links and qualifiers. \\
    P09 Document-to-Video & 15 & Research PDF or ad brief & Author a self-contained visual explainer conveying accurate methods, data, or product usage. \\
    \bottomrule
  \end{tabularx}
\end{table}

FrontierCutBench organizes 225 tasks across 9 categories along a three-tier spectrum of ground-truth determinacy (Table~\ref{tab:composition}), bridging everyday footage editing with frontier \emph{Code2Video} and programmatic generation tasks:

\begin{itemize}[leftmargin=1.5em,itemsep=3pt]
  \item \textbf{L1 $\cdot$ Deterministic (90 tasks).} Tasks admitting an exact, unique reference target: extracting multi-phase events from long footage while excluding replays (\textit{P01}), isolating a moving subject from complex backgrounds and handheld props onto chroma green (\textit{P02}), and blindly locating and repairing multiple localized spatial and temporal corruptions without degrading clean frames or audio (\textit{P03}).
  \item \textbf{L2 $\cdot$ Reference-Guided (90 tasks).} Tasks permitting valid editorial choices while anchored to partial ground truth: rebuilding a reference motion-graphics video from decomposed components into an editable programmatic project (\textit{P04}), cutting long unedited interviews around three target topics with clean question cards (\textit{P05}), and editing raw footage to match beats, phrases, and rests of a complete music track (\textit{P06}).
  \item \textbf{L3 $\cdot$ Open-Ended (45 tasks).} Creative production tasks with no single canonical cut: directing synchronized multi-camera coverage (\textit{P07}), distilling hour-long films, documentaries, or lectures into faithful narrative summaries (\textit{P08}), and generating structured visual explainer videos directly from scientific papers or product briefs (\textit{P09}).
\end{itemize}

\subsubsection{Ground Truth and Rubric Annotation}
\label{sec:annotation}

Because each category differs in supervision structure, we construct verifier-side ground truth and rubrics using tailored pipelines matched to the nature of each task:

\begin{itemize}[leftmargin=1.5em,itemsep=2.5pt]
  \item \textbf{P01 (Human event-ledger annotation).} Annotators mark exact onset, core action, and outcome timestamps for every qualifying event across the full source video, explicitly distinguishing live occurrences from broadcast replays and near-miss distractors.
  \item \textbf{P02 (Model-assisted matting with human audit).} High-resolution foreground masks are extracted with SAM~2.1~\cite{ravi2024sam2} initialized from verified subject boxes, followed by targeted edge, occlusion, and prop-separation audits across sampled keyframes.
  \item \textbf{P03 (Controlled multi-fault synthesis).} Clean master videos are programmatically corrupted over localized, non-overlapping intervals spanning five reversible fault families (color shifts, geometric distortion, orientation flips, frame-order swaps, and cadence glitches), yielding exact frame- and pixel-aligned ground truth while preserving bit-exact audio and clean regions.
  \item \textbf{P04 (Native programmatic ground truth).} Each task originates from a parameterized motion-graphics reference project with decomposed graphic assets and exact scene, text, and timing specifications, providing naturally paired visual and structural ground truth.
  \item \textbf{P05 (ASR-assisted transcript and claim grounding).} Word-level transcripts generated via Whisper~\cite{radford2023whisper} anchor audio-verified three-chapter claim checklists, speaker identities, and redundancy/filler boundaries.
  \item \textbf{P06 (Multi-expert musical beat annotation).} Multiple annotators with musical training independently mark mandatory beat cuts, structural phrases, and intentional rests along each track's audio waveform; annotations are reconciled into consensus rhythmic cues.
  \item \textbf{P07--P09 (Editorial rubrics and source checklists).} Without a single canonical edit, L3 tasks are accompanied by task-specific editorial rubrics, synchronized multi-camera timelines and speaker intervals (P07), source-grounded narrative claim ledgers (P08), and document-linked factual checklists (P09).
\end{itemize}

\subsection{Evaluation}
\label{sec:evaluation}

FrontierCutBench evaluates every deliverable on a unified $0$--$100$ scale under strict production standards requiring complete, faithful, and artifact-free execution. All submissions first pass automated decoding and task-integrity checks (e.g., stream validity, editable-project verification for P04, and intact music alignment for P06), denoted by an indicator $\mathbb{I}_{\text{gate}} \in \{0,1\}$. Beyond these gates, each determinacy tier maps its measurements to $[0,100]$ through a concise, interpretable scoring formulation (more specific category-level formulations appear in Appendix~\ref{app:scoring}).

\paragraph{L1: Programmatic Exact-GT Mapping (P01--P03).}
All L1 categories are graded deterministically in code without multimodal LLM judges:
\begin{align}
  S_{\text{P01}} &= 100 \cdot \bar{c}_{\text{event}} \cdot P_{\text{focus}} \cdot A_{\text{orig}}, \label{eq:l1_t01} \\
  S_{\text{P02}} &= 100 \cdot G_{\text{mask}}\bigl(\text{IoU}_{\text{subj}},\, \text{IoU}_{\text{edge}}\bigr) \cdot Q_{\text{matte}}, \label{eq:l1_t02} \\
  S_{\text{P03}} &= 100 \cdot G_{\text{net}} \cdot A_{\text{audio}} \cdot P_{\text{clean}}. \label{eq:l1_t03}
\end{align}
In Eq.~\ref{eq:l1_t01}, $\bar{c}_{\text{event}} \in [0,1]$ averages complete setup--action--outcome coverage across all target events, $P_{\text{focus}} \in [0,1]$ rewards concise focus on live events while penalizing extraneous footage or replays, and $A_{\text{orig}} \in [0,1]$ verifies original synchronized audio. In Eq.~\ref{eq:l1_t02}, $G_{\text{mask}} \in [0,1]$ jointly enforces whole-body and fine-boundary matting overlap, coupled with rendering quality $Q_{\text{matte}} \in [0,1]$ covering temporal stability, foreground color fidelity, and chroma purity. In Eq.~\ref{eq:l1_t03}, $G_{\text{net}} \in [0,1]$ aggregates net error reduction across injected fault families, $A_{\text{audio}} \in [0,1]$ measures audio preservation, and $P_{\text{clean}} \in (0,1]$ penalizes collateral degradation on healthy frames.

\paragraph{L2: Reference-Anchored Defect Deduction (P04--P06).}
To accommodate valid creative variation while penalizing concrete craft flaws, L2 couples objective reference alignment $M_{\text{ref}} \in [0,1]$ with severity-weighted deductions $\Delta_{\text{def}}$ over independent, timestamped audiovisual and duration defects identified by a blinded multimodal judge:
\begin{equation}
  S_{\text{L2}} = \mathbb{I}_{\text{gate}} \cdot \Phi_{\text{L2}}\!\bigl(M_{\text{ref}},\, \Delta_{\text{def}}\bigr) \in [0,100],
  \label{eq:l2_general}
\end{equation}
where $\Phi_{\text{L2}}$ integrates reference fidelity (layout and motion alignment in P04, cross-chapter claim coverage in P05, and intact music alignment in P06) with the post-deduction craft quality (category formulations in Appendix~\ref{app:scoring}).

\paragraph{L3: Grounded Rubric Scoring and Technical Deductions (P07--P09).}
For open-ended creative tasks, evaluation combines objective signal checks $M_{\text{sig}}$ (audio integrity, A/V synchronization, and camera-trace speaker visibility) with blinded, evidence-anchored rubric ratings $\mathbf{r}$ on a standardized six-level scale, minus independent technical and duration penalties $\Delta_{\text{tech}}$:
\begin{equation}
  S_{\text{L3}} = \mathbb{I}_{\text{gate}} \cdot \operatorname{clip}_{[0,100]}\!\bigl(100 \cdot \mathcal{R}(\mathbf{r}, M_{\text{sig}}) - \Delta_{\text{tech}}\bigr),
  \label{eq:l3_general}
\end{equation}
where $\mathcal{R}(\mathbf{r}, M_{\text{sig}}) \in [0,1]$ aggregates core editorial criteria (directing motivation and continuity in P07, source-corroborated narrative clarity and faithfulness in P08, and factual accuracy, demonstration quality, and visual readability in P09).

\paragraph{Overall Score.}
Category scores $S_{P_k}$ average all tasks within category $P_k$, and level means $S_{\text{L1}}, S_{\text{L2}}, S_{\text{L3}}$ average their three constituent categories. Because L1 and L2 contain 30 tasks per category whereas open-ended L3 contains 15, we compute the overall benchmark score as the \emph{macro-average across all 9 categories}, equivalently the unweighted mean of the three determinacy levels:
\begin{equation}
  S_{\text{overall}} = \frac{1}{9}\sum_{k=1}^{9} S_{P_k} = \frac{1}{3}\bigl(S_{\text{L1}} + S_{\text{L2}} + S_{\text{L3}}\bigr),
  \label{eq:overall}
\end{equation}
ensuring that open-ended creative production carries equal weight alongside deterministic and reference-guided editing rather than being under-weighted by task count.

\section{Experiments}
\label{sec:experiments}

\subsection{Experimental Setting}
\label{sec:exp_setting}

We evaluate 13 autonomous agents across all 225 tasks, spanning ten coding and multimodal CLI agents (Codex: GPT-6.3-astra, GPT-6.2-astra, GPT-6.2-sol; Antigravity: Gemini~4~Neon; Claude Code: Claude Opus~5.5; ZCode: GLM-5.4; DeepSeek Harness(DSH): DeepSeek-v4.1-Flash; Kimi CLI: Kimi-K3.1-Pro; Qwen Code: Qwen4-Max; and CodeBuddy: Hunyuan-4) alongside three commercial native applications (Manus~2.0, ChatCut, and CapCut EditPilot). Every coding model runs at its \textbf{highest supported reasoning effort} (\texttt{max}, or \texttt{xhigh} for Gemini~4~Neon in Antigravity), except Claude Opus~5.5, which runs at \texttt{high} effort across all tasks because \texttt{max} effort incurs excessive reasoning latency and frequent task timeouts. All systems receive identical public briefs and read-only source media; tasks with explicit refusal, execution failure, timeout, or missing/invalid deliverables are scored~0. Full runtime settings, judge independence checks, and cost accounting appear in Appendix~\ref{app:protocols}.

Every submitted video passes automated stream and full-decode verification prior to grading. L1 tasks (P01--P03) are evaluated deterministically without any VLM, while L2 and L3 tasks (P04--P09) combine programmatic checks with blinded audiovisual judging by Gemini~4~Neon at medium thinking effort, with system identities stripped across all prompts and media containers. Notably, on purely programmatic L1 tasks where no VLM judge participates, Gemini~4~Neon already ranks second (49.57), matching its L2/L3 tier standing and indicating no anomalous judge self-preference (Appendix~\ref{app:runtime}).

\begin{table}[!htb]
  \caption{Performance of 13 autonomous agents across all 225 FrontierCutBench tasks (0--100, $\uparrow$), ranked by Overall 9-category macro-average (Eq.~\ref{eq:overall}). \textbf{Bold} and \underline{underlined} entries mark the best and second-best scores per column; shaded rows highlight the leading tier. Coding models run at highest reasoning effort (\texttt{max}; \texttt{xhigh} for Gemini~4~Neon), except Claude Opus~5.5 at \texttt{high} effort to avoid thinking-time timeouts. Tasks with explicit refusal, timeout, or missing/invalid deliverables are scored 0. P01: Event Extraction; P02: Human Matting; P03: Video Restoration; P04: Motion Replication; P05: Interview Fine Cut; P06: Music-Beat Editing; P07: Multi-Cam Directing; P08: Long-Form Summary; P09: Document-to-Video.}
  \label{tab:main_results}
  \centering
  \renewcommand{\arraystretch}{1.46}
  \setlength{\tabcolsep}{6.2pt}
  \resizebox{\linewidth}{!}{%
  \begin{tabular}{@{}l c ccc ccc ccc@{}}
    \toprule
    \multirow{2}{*}{\textbf{Model}} & \multirow{2}{*}{\textbf{Overall}} & \multicolumn{3}{c}{\textbf{L1: Deterministic}} & \multicolumn{3}{c}{\textbf{L2: Ref-Guided}} & \multicolumn{3}{c}{\textbf{L3: Open-Ended}} \\
    \cmidrule(lr){3-5}\cmidrule(lr){6-8}\cmidrule(lr){9-11}
    & & \textbf{P01} & \textbf{P02} & \textbf{P03} & \textbf{P04} & \textbf{P05} & \textbf{P06} & \textbf{P07} & \textbf{P08} & \textbf{P09} \\
    \midrule
    \rowcolor{brandbg!70}
    \modelcell{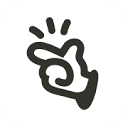}{Manus 2.0}{Native App} & \textbf{56.82} & \textbf{37.51} & 47.04 & 61.58 & 86.49 & \textbf{57.25} & \textbf{52.05} & \textbf{54.84} & \textbf{52.18} & 62.41 \\
    \rowsep
    \rowcolor{brandbg!70}
    \modelcell{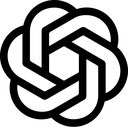}{GPT-6.3-astra}{Codex} & \underline{56.79} & 33.95 & \textbf{48.41} & \textbf{73.47} & \textbf{94.61} & 49.98 & 47.22 & 51.08 & \underline{49.02} & \underline{63.38} \\
    \rowsep
    \rowcolor{brandbg!70}
    \modelcell{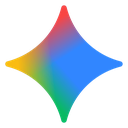}{Gemini 4 Neon}{Antigravity} & 55.87 & \underline{35.60} & \underline{47.41} & \underline{65.70} & \underline{86.79} & \underline{55.69} & 49.46 & \underline{51.74} & 47.62 & 62.82 \\
    \rowsep
    \modelcell{openai}{GPT-6.2-astra}{Codex} & 48.41 & 32.37 & 37.44 & 50.15 & 64.37 & 40.81 & \underline{51.09} & 49.69 & 48.06 & 61.68 \\
    \rowsep
    \modelcell{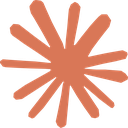}{Claude Opus 5.5}{Claude Code} & 47.14 & 26.88 & 40.42 & 38.95 & 84.77 & 35.41 & 46.69 & 49.83 & 42.09 & 59.20 \\
    \rowsep
    \modelcell{openai}{GPT-6.2-sol}{Codex} & 46.92 & 33.16 & 38.25 & 35.99 & 66.19 & 37.91 & 49.80 & 50.22 & 46.91 & \textbf{63.87} \\
    \rowsep
    \modelcell{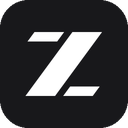}{GLM-5.4}{ZCode} & 40.49 & 16.05 & 42.81 & 25.06 & 74.01 & 28.62 & 41.39 & 47.42 & 34.73 & 54.28 \\
    \rowsep
    \modelcell{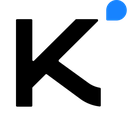}{Kimi-K3.1-Pro}{Kimi CLI} & 40.45 & 24.01 & 38.53 & 23.81 & 76.23 & 25.39 & 36.67 & 50.68 & 31.04 & 57.69 \\
    \rowsep
    \modelcell{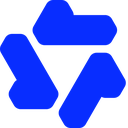}{Qwen4-Max}{Qwen Code} & 39.57 & 20.33 & 37.15 & 22.77 & 73.97 & 27.34 & 41.51 & 44.33 & 31.73 & 56.96 \\
    \rowsep
    \modelcell{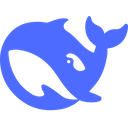}{DeepSeek-v4.1-Flash}{DSH} & 38.24 & 15.78 & 40.36 & 20.12 & 67.93 & 24.30 & 41.12 & 40.65 & 33.39 & 60.54 \\
    \rowsep
    \modelcell{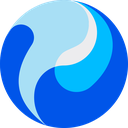}{Hunyuan-4}{CodeBuddy} & 32.69 & 12.67 & 25.91 & 17.10 & 71.36 & 21.34 & 35.05 & 39.44 & 27.48 & 43.85 \\
    \rowsep
    \modelcell{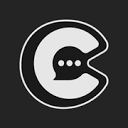}{ChatCut}{Native App} & 32.48 & 13.98 & 17.68 & 18.99 & 60.94 & 23.24 & 45.26 & 40.52 & 20.13 & 51.58 \\
    \rowsep
    \modelcell{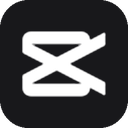}{CapCut EditPilot}{Native App} & 4.03 & 3.25 & 0.00 & 0.81 & 0.00 & 2.64 & 0.00 & 12.83 & 16.78 & 0.00 \\
    \bottomrule
  \end{tabular}%
  }
\end{table}

\subsection{Overall Performance}
\label{sec:overall_perf}

\paragraph{End-to-end video editing leaves substantial headroom even for frontier agents.}
Table~\ref{tab:main_results} and Figure~\ref{fig:overview} summarize performance across all 225 tasks. No evaluated system reaches 60/100 overall, and seven of the thirteen configurations score below 41/100. At the top, \textbf{Manus~2.0} ranks first overall (56.82), followed closely by \textbf{GPT-6.3-astra} (56.79) and \textbf{Gemini~4~Neon} (55.87). Together, this leading tier opens a 7.5-point margin over the second tier of GPT-6.2-astra (48.41), Claude Opus~5.5 (47.14), and GPT-6.2-sol (46.92), followed by a mid-tier cluster of GLM-5.4 (40.49), Kimi-K3.1-Pro (40.45), Qwen4-Max (39.57), and DeepSeek-v4.1-Flash (38.24), then Hunyuan-4 (32.69) and ChatCut (32.48). CapCut EditPilot scores 4.03 overall due to frequent refusals and missing deliverables on tasks outside built-in templates. Within-task dispersion remains wide across every category (mean within-task SD 15.09--28.00 across all 13 systems), confirming strong discriminative power (full tier breakdowns and uncertainty intervals appear in Appendix~\ref{app:cost}).

\paragraph{Frontier leaders diverge cleanly between creative craft, exact execution, and cross-tier balance.}
Within this leading tier, the top three agents achieve their scores through distinct profiles (Table~\ref{tab:main_results} and Figure~\ref{fig:radar}). \textbf{Manus~2.0 excels in creative, narrative, and rhythm-driven editing}, leading L2 (65.26) and L3 (56.48) while taking first place in five of nine categories: P01 Event Extraction (37.51), P05 Interview Fine Cut (57.25), P06 Music-Beat Editing (52.05), P07 Multi-Cam Directing (54.84), and P08 Long-Form Summary (52.18). \textbf{GPT-6.3-astra excels in exact signal processing and programmatic execution}, leading L1 (51.94), taking first place in P02 Human Matting (48.41), dominating P03 Video Restoration (73.47 vs.\ Manus~2.0's 61.58, +11.89), and achieving 94.61 on P04 Motion Replication (+8.12 over Manus~2.0). \textbf{Gemini~4~Neon} is the most balanced all-rounder, placing second in six of nine categories (P01--P05 and P07) while incurring 12 timeouts or execution errors under the fixed runtime budget (scored~0). Meanwhile, GPT-6.2-sol claims the narrow top spot on P09 Document-to-Video (63.87), underscoring that no single system dominates every editorial modality.

\begin{takeaway}
\textbf{Takeaway 1:} Frontier agents plateau below 60/100 overall; Manus~2.0 takes first place, closely joined in the leading tier by GPT-6.3-astra and Gemini~4~Neon through distinct strengths in creative editing, exact programmatic execution, and cross-tier balance.
\end{takeaway}

\subsection{Model Capabilities across Tasks}
\label{sec:task_profiles}

\begin{figure}[!htb]
  \centering
  \includegraphics[width=\linewidth]{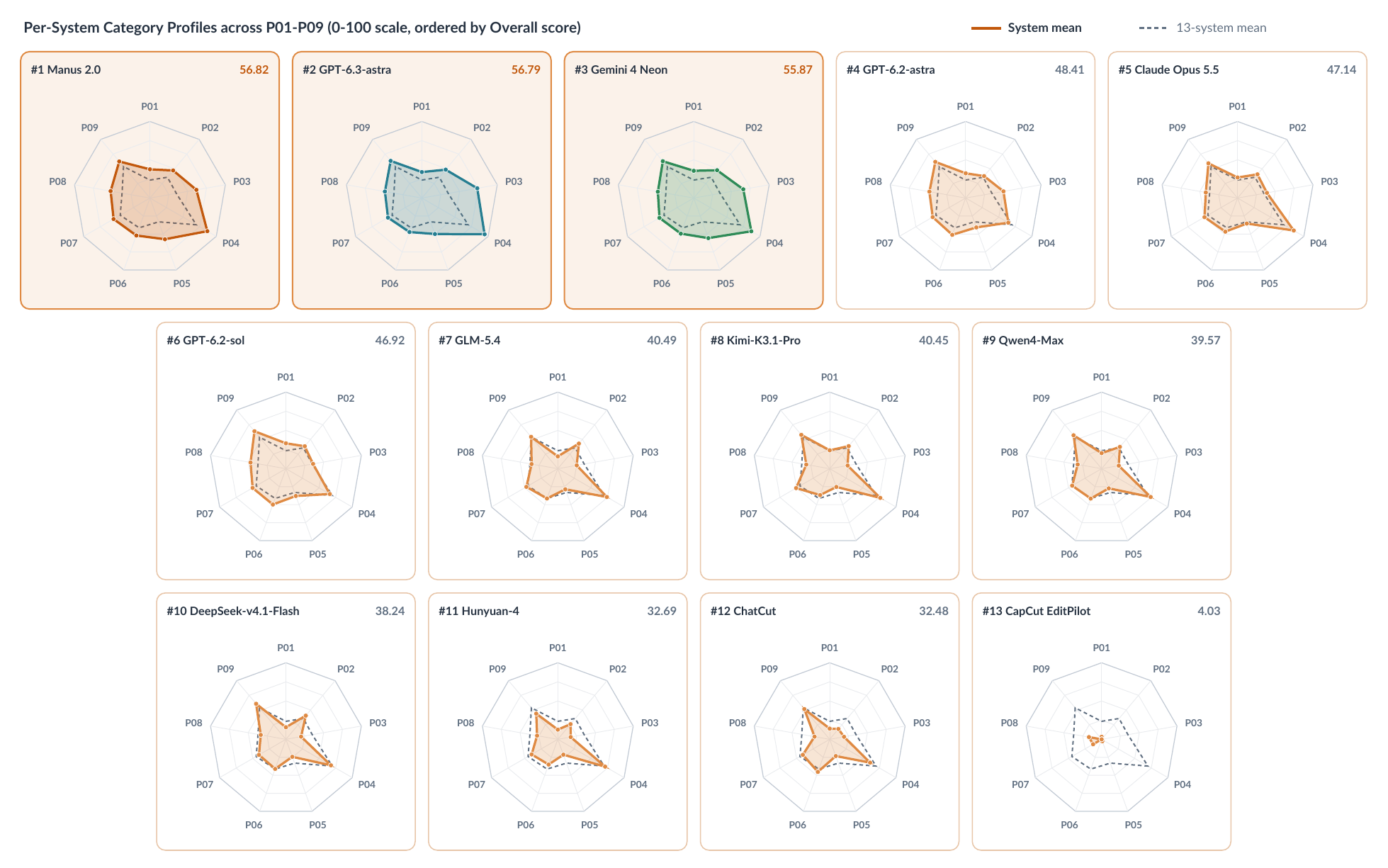}
  \caption{Task-category profiles across P01--P09 in overall-score order for all 13 systems. Solid polygons indicate each system's category means; dashed contours show the 13-system cross-model mean (shared 0--100 scale).}
  \label{fig:radar}
\end{figure}

Figure~\ref{fig:radar} plots each system's 9-category performance profile against the 13-system cross-model mean, exposing task-level strengths and failure patterns that overall averages obscure.

\paragraph{Exact-ground-truth L1 tasks remain a primary bottleneck.}
When scoring enforces exact temporal boundaries or pixel precision, every system suffers steep drops (cross-system means: 23.50 on P01, 35.49 on P02, and 34.96 on P03). P01 Event Extraction peaks at only 37.51 (Manus~2.0, followed by Gemini~4~Neon at 35.60): agents achieve solid event recall (median 0.884) yet lose heavily on setup--action--outcome phase completeness (median 0.679) and focus precision (median 0.555) by truncating setups or retaining broadcast replays. P02 Human Matting peaks at 48.41 (GPT-6.3-astra, followed by Gemini~4~Neon at 47.41): agents isolate coarse silhouettes well (median body IoU 0.922) but struggle at fine 3\,px boundaries (median boundary IoU 0.495) and inter-frame stability (median 0.865). On P03 Video Restoration, only GPT-6.3-astra (73.47), Gemini~4~Neon (65.70), Manus~2.0 (61.58), and GPT-6.2-astra (50.15) reliably detect and repair mixed faults without collateral damage to healthy frames, while most remaining systems fall below 39.

\paragraph{Frontier Code2Video and generation tasks reveal strong programmatic potential.}
P04 Motion Replication achieves the highest scores across the benchmark (cross-system mean 69.82), led by GPT-6.3-astra (94.61), Gemini~4~Neon (86.79), Manus~2.0 (86.49), and Claude Opus~5.5 (84.77), with eight additional agents exceeding 60/100 via executable HTML/SVG/CSS rendering and visual self-checks. On P09 Document-to-Video, the top six systems cluster tightly around 60.5--63.9 (GPT-6.2-sol 63.87, GPT-6.3-astra 63.38, Gemini~4~Neon 62.82, Manus~2.0 62.41, GPT-6.2-astra 61.68, DeepSeek-v4.1-Flash 60.54). Even so, motion-timing fidelity in P04 (median dynamic fidelity 0.688 vs.\ visual fidelity 0.866) and factual completeness in P09 still separate polished programmatic animations from brittle slide decks.

\paragraph{Long-horizon audiovisual editing tests sustained editorial control.}
Across P05 Interview Fine Cut (mean 33.07), P06 Music-Beat Editing (41.33), P07 Multi-Cam Directing (44.87), and P08 Long-Form Summary (37.01), performance scales closely with sustained long-context editorial planning. On P05, Manus~2.0 (57.25) and Gemini~4~Neon (55.69) pull ahead of GPT-6.3-astra (49.98) and mid-tier systems (24.30--35.41) by preserving all three required chapters instead of dropping weaker segments (median weakest-chapter coverage is 0.500). On P06, Manus~2.0 (52.05) and GPT-6.2-astra (51.09) edge GPT-6.2-sol (49.80) and Gemini~4~Neon (49.46), showing that musical beat alignment demands sustained rhythmic pacing beyond standard scripting. On L3 directing and summarization (P07--P08), Manus~2.0 leads both categories (54.84 and 52.18), while mid-tier systems plateau near 31--35 on hour-long P08 summarization due to narrative omissions and weakened causal continuity.

\begin{takeaway}
\textbf{Takeaway 2:} Across the vast majority of evaluated agents (12 of 13, all except template-bound CapCut EditPilot), programmatic video creation (P04, P09) consistently outperforms both exact real-footage post-production (P01--P03) and long-horizon narrative editing (P05, P08).
\end{takeaway}

\subsection{Capability Dimensions and Defect Analysis}
\label{sec:capability_dims}

\begin{figure}[!htb]
  \centering
  \includegraphics[width=\linewidth]{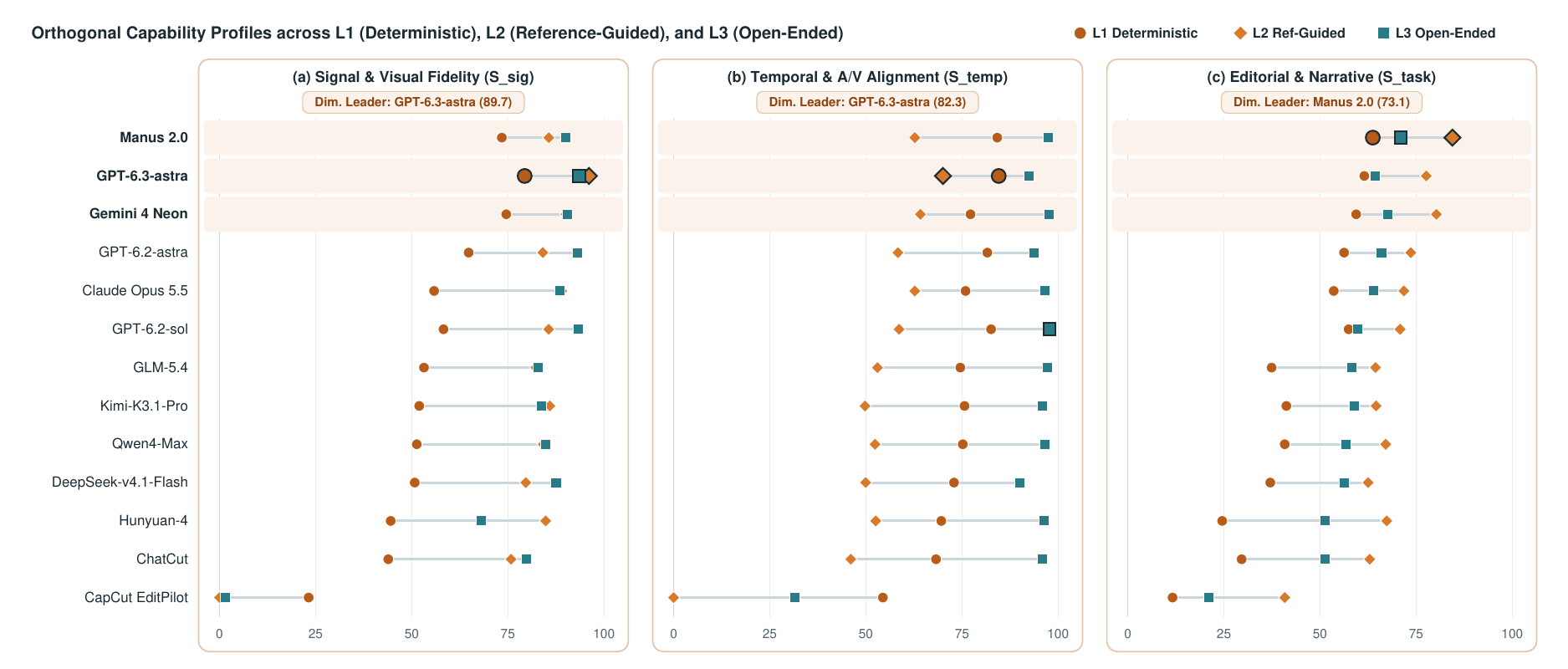}
  \caption{Orthogonal capability profiles for signal and visual fidelity ($S_{\text{sig}}$), temporal and audiovisual alignment ($S_{\text{temp}}$), and editorial and narrative fulfillment ($S_{\text{task}}$) on a 0--100 scale across all 13 systems. Markers denote L1, L2, and L3 means; black-outlined markers highlight level-wise maxima.}
  \label{fig:capabilities}
\end{figure}

To diagnose bottlenecks beyond individual categories, we project subdimension metrics onto three orthogonal capability dimensions normalized to $[0,100]$: \textbf{Signal \& Visual Fidelity ($S_{\text{sig}}$)}, aggregating matting accuracy (P02), restoration and clean-region protection (P03), foreground motion-graphics fidelity (P04), and visual readability (P09); \textbf{Temporal \& Audiovisual Alignment ($S_{\text{temp}}$)}, aggregating event phase completeness and original audio (P01), matting temporal stability (P02), motion dynamics (P04), beat synchronization (P06), and multi-camera clock/A/V sync (P07); and \textbf{Editorial \& Narrative Fulfillment ($S_{\text{task}}$)}, aggregating focused event precision (P01), thematic chapter coverage (P05), speaker visibility (P07), source-corroborated summarization (P08), and factual visual explanation (P09). Figure~\ref{fig:capabilities} summarizes these profiles by tier.

\paragraph{Programmatic precision and visual self-checks drive signal fidelity ($S_{\text{sig}}$).}
GPT-6.3-astra leads $S_{\text{sig}}$ on every tier (L1 79.37, L2 96.09, L3 93.56; mean 89.67), ahead of Gemini~4~Neon (85.09), Manus~2.0 (83.04), GPT-6.2-astra (80.65), GPT-6.2-sol (79.05), and Claude Opus~5.5 (77.77). Mid-tier agents cluster between 72.7 and 73.9, constrained primarily by L1 pixel fidelity (50.8--53.2) even when their L2/L3 static visuals look clean (79--88).

\paragraph{Dynamic timing lags sharply behind static visual craft ($S_{\text{temp}}$).}
While most agents maintain high L3 stream synchronization in P07 (90.1--97.8), L2 dynamic timing and music-beat synchronization cause a pronounced dip across every system: even leading GPT-6.3-astra (mean 82.34, L2 70.05), Manus~2.0 (81.46, L2 62.72), and Gemini~4~Neon (79.65, L2 64.16) fall 15--30 points below their L1/L3 temporal scores, and mid-tier models drop to 49.8--53.0 on L2.

\paragraph{Editorial and narrative fulfillment ($S_{\text{task}}$) explains Manus~2.0's creative lead.}
Mirroring GPT-6.3-astra's sweep of $S_{\text{sig}}$, Manus~2.0 leads $S_{\text{task}}$ on every tier (L1 63.72, L2 84.44, L3 71.00; mean 73.06), surpassing Gemini~4~Neon (69.09), GPT-6.3-astra (67.83), GPT-6.2-astra (65.29), and Claude Opus~5.5 (63.10). Mid-tier systems drop to 51.9--54.9, confirming that preserving thematic completeness and source faithfulness across hour-long footage remains far harder than rendering visually clean frames.

\paragraph{Taxonomy of recurring defect families.}
Auditing evaluated runs across all 13 systems reveals six recurring defect families spanning execution, perception, signal processing, and editorial reasoning (Table~\ref{tab:failure_modes}). Outright execution, timeout, or refusal failures occur in only 2.2\% of all runs, whereas valid deliverables exhibit high defect incidence: signal and collateral degradation appears in 75.8\% of P02--P03 runs, temporal boundary and replay errors appear in 65.4\% of P01/P05/P08 runs, and programmatic timing/layout drift appears in 56.9\% of P04/P09 runs.

\begin{table}[!htb]
  \caption{Taxonomy of recurring defect families observed across all 13 systems on FrontierCutBench. Incidence reports the percentage of runs within each defect family's applicable categories in which that defect occurs.}
  \label{tab:failure_modes}
  \centering
  \resizebox{\linewidth}{!}{%
  \begin{tabular}{@{}l l l c@{}}
    \toprule
    \textbf{Defect Family} & \textbf{Primary Categories} & \textbf{Observable Manifestation} & \textbf{Incidence (\%)} \\
    \midrule
    Execution, Timeout \& Refusal Failure & P01--P09 & Refused execution, timeout, missing/undecodable video, or absent project & 2.2 \\
    Temporal Boundary \& Replay Error & P01, P05, P08 & Truncated event setups/outcomes, retained broadcast replays, or abrupt cuts & 65.4 \\
    Signal \& Collateral Degradation & P02, P03 & Boundary halos, retained props, flicker, or unintended alteration of clean frames & 75.8 \\
    Audiovisual \& Beat Desync & P01, P06, P07 & Off-beat cuts, modified music track, camera--audio drift, or timeline jumps & 43.3 \\
    Programmatic Layout \& Timing Drift & P04, P09 & Static slides, clipped text, broken SVG/layer hierarchy, or mistimed motion & 56.9 \\
    Narrative Omission \& Factual Drift & P05, P08, P09 & Dropped chapters, uncorroborated summary claims, or inaccurate technical data & 52.9 \\
    \bottomrule
  \end{tabular}%
  }
\end{table}

\begin{takeaway}
\textbf{Takeaway 3:} Outright execution failures are now rare (2.2\%); across all three capability dimensions, the dominant bottlenecks are signal and collateral artifacts, dynamic timing and temporal boundary errors, and long-form narrative omissions.
\end{takeaway}

\subsection{Cost Efficiency and Pareto Analysis}
\label{sec:cost}

\begin{figure}[!htb]
  \centering
  \includegraphics[width=\linewidth]{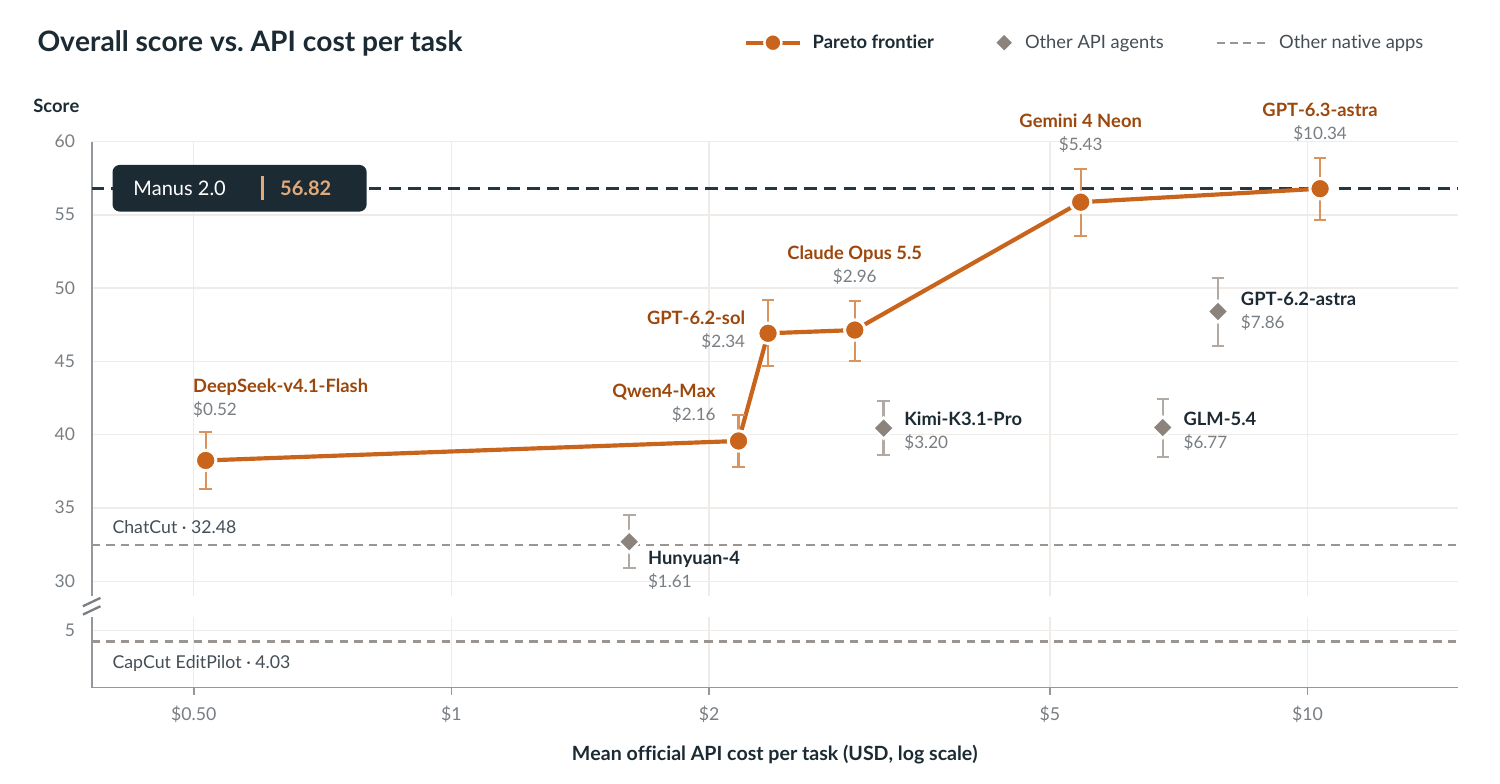}
  \caption{Overall score versus mean official API cost per task (USD, log scale) across the ten API-metered CLI agents, with 95\% task-bootstrap vertical confidence intervals and the score--cost Pareto frontier (orange circles and line; dominated API agents as gray diamonds). The three commercial native apps (Manus~2.0, ChatCut, and CapCut EditPilot) are overlaid as horizontal dashed score reference lines across a broken vertical axis.}
  \label{fig:cost}
\end{figure}

Figure~\ref{fig:cost} plots overall score against mean official API cost per task in USD (log scale) across the ten API-metered CLI agents, computed from logged uncached input, prompt-cache read, and output tokens using each provider's published standard API rates. Because retail subscription and credit billing for the three commercial native apps (Manus~2.0, ChatCut, and CapCut EditPilot) is not directly comparable to raw API token pricing, they are overlaid as horizontal score reference lines (with actual billed spend reported separately in Appendix~\ref{app:cost}).

\paragraph{Score--cost Pareto frontier.}
Six API-metered agents define a clear ascending Pareto frontier spanning a 20$\times$ cost range (Figure~\ref{fig:cost}): \textbf{DeepSeek-v4.1-Flash} (\$0.52/task $\rightarrow$ 38.24) anchors the ultra-budget tier and already outperforms the ChatCut reference line (32.48) by nearly 6 points; \textbf{Qwen4-Max} (\$2.16 $\rightarrow$ 39.57), \textbf{GPT-6.2-sol} (\$2.34 $\rightarrow$ 46.92), and \textbf{Claude Opus~5.5} (\$2.96 $\rightarrow$ 47.14, aided by a 97.0\% prompt-cache hit rate) anchor the mid-budget tier; and \textbf{Gemini~4~Neon} (\$5.43 $\rightarrow$ 55.87) and \textbf{GPT-6.3-astra} (\$10.34 $\rightarrow$ 56.79) define the frontier tier, closely matching the Manus~2.0 reference line (56.82). Notably, Gemini~4~Neon delivers a +8.73-point leap over Claude Opus~5.5 while costing nearly 2$\times$ less than GPT-6.3-astra for comparable top-tier quality.

\paragraph{Higher expenditure does not guarantee superior editing quality.}
Four API-metered agents fall strictly below the Pareto frontier: \textbf{GPT-6.2-astra} (\$7.86/task $\rightarrow$ 48.41) and \textbf{GLM-5.4} (\$6.77/task $\rightarrow$ 40.49) both cost more than Gemini~4~Neon (\$5.43 $\rightarrow$ 55.87) while trailing by 7.5--15.4 points; similarly, \textbf{Kimi-K3.1-Pro} (\$3.20 $\rightarrow$ 40.45) and \textbf{Hunyuan-4} (\$1.61 $\rightarrow$ 32.69) are strictly dominated by cheaper, higher-scoring API alternatives. High cache reuse paired with concise tool-use loops consistently outperforms prolonged multi-turn retries.

\subsection{Qualitative Comparison}
\label{sec:qualitative}

\begin{figure}[!tbp]
  \centering
  \includegraphics[width=\linewidth,height=0.80\textheight,keepaspectratio]{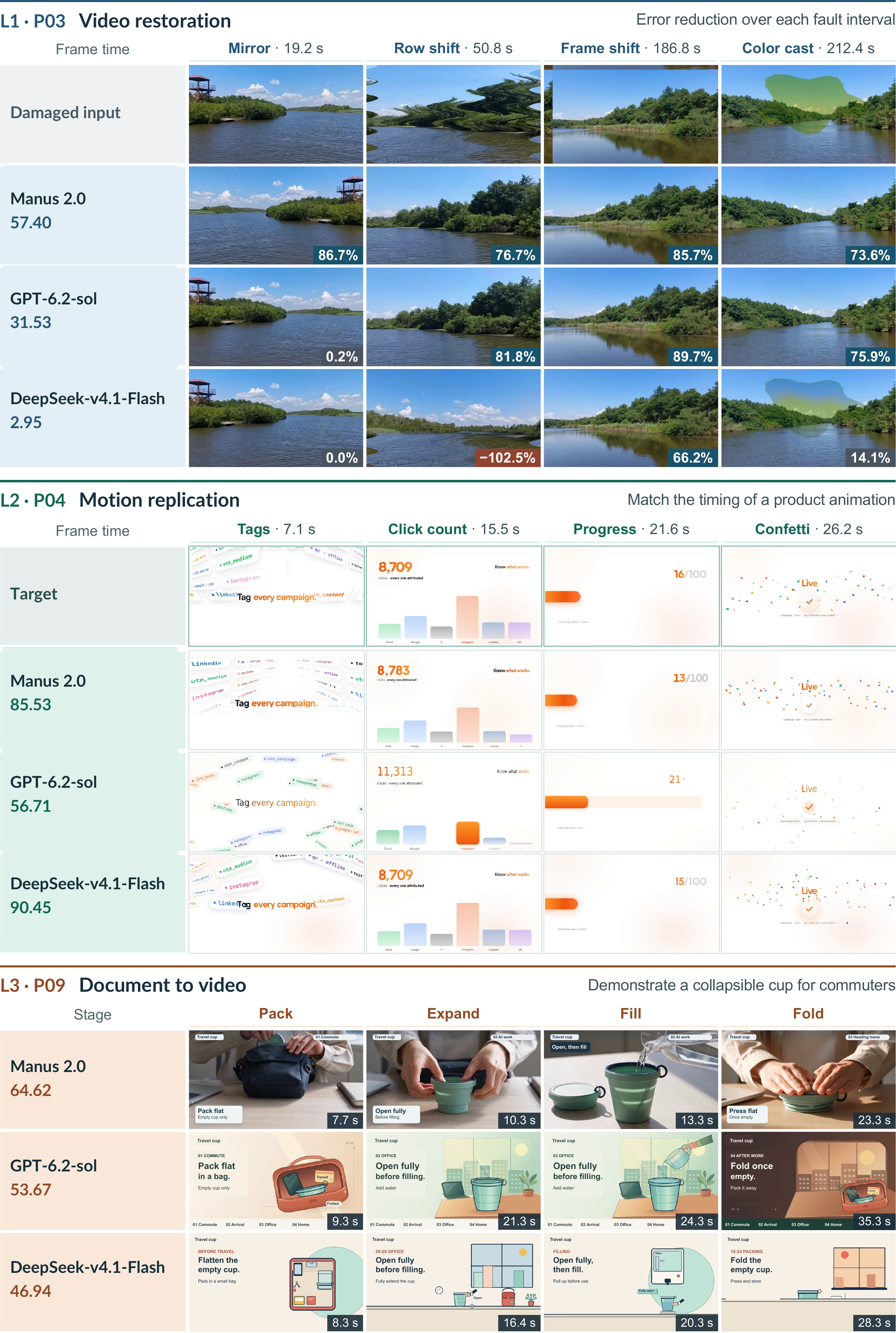}
  \caption{Full-video scores and selected frames across L1 (P03), L2 (P04), and L3 (P09). Left labels report each system's whole-video score; P03 overlays show error reduction over each fault interval, P04 aligns target and output frames by time, and P09 aligns narrative stages by content.}
  \label{fig:qualitative}
\end{figure}

We compare three systems with overall scores of 56.82, 46.92, and 38.24 in the order shown in Figure~\ref{fig:qualitative}. Each output row follows a single video in time. We select one example per level for inspection and give one per task family in Appendix~\ref{app:visuals}. These cases illustrate specific editing decisions. Aggregate comparisons use all 225 tasks.

\paragraph{Repairing four faults in one video.} Figure~\ref{fig:qualitative} samples four of ten damaged intervals in a five-minute boat tour. The lookout tower belongs on the right. Only Manus restores its position, reducing mirror error by 86.7\%. GPT-6.2-sol achieves the largest reductions on the other three intervals. DeepSeek partially corrects the frame shift, but its row distortion more than doubles the input error.

\paragraph{Matching animation timing.} At 15.5\,s the target counter reads 8,709. DeepSeek matches the count and the heights of all six bars. Manus shows 8,783, while GPT-6.2-sol has reached 11,313 and the third bar is barely visible. At 21.6\,s, the target shows 16/100. Manus shows 13/100, GPT-6.2-sol shows 21\%, and DeepSeek shows 15/100. DeepSeek leads this task on both programmatic fidelity and review score.

\paragraph{Showing a product in use.} The brief asks commuters to fully expand a cup before filling it and empty it before folding. Manus shows hands extending and collapsing the cup. GPT-6.2-sol illustrates the open cup and emphasizes the sequence in its closing instructions. The two systems receive opposite ratings for demonstration and call to action (4/5 and 3/5 vs.\ 3/5 and 4/5). DeepSeek uses a small diagram of the cup beside a dispenser and receives 3/5 on both criteria.

\subsection{Agreement with Human Judgments}
\label{sec:human_agreement}

We compare blinded rankings of anonymous edits with FrontierCutBench scores for the full videos. For each pair of edits, we measure how often raters prefer the higher-scoring edit (Human--Score) and how often two raters prefer the same edit (Human--Human). Appendix~\ref{app:human_eval} describes the human evaluation protocol.

\begin{table}[!htb]
  \caption{Pairwise agreement between human rankings and FrontierCutBench scores across all nine categories. Both rows use the same pairs of edits with distinct scores.}
  \label{tab:human_agreement}
  \centering
  \footnotesize
  \setlength{\tabcolsep}{8pt}
  \resizebox{\linewidth}{!}{%
  \begin{tabular}{@{}l*{10}{c}@{}}
    \toprule
    \multirow{2}{*}{\textbf{Agreement (\%)}} & \multirow{2}{*}{\textbf{Overall}} &
    \multicolumn{3}{c}{\textbf{L1}} & \multicolumn{3}{c}{\textbf{L2}} & \multicolumn{3}{c}{\textbf{L3}} \\
    \cmidrule(lr){3-5}\cmidrule(lr){6-8}\cmidrule(lr){9-11}
    & & \textbf{P01} & \textbf{P02} & \textbf{P03} & \textbf{P04} & \textbf{P05} & \textbf{P06} & \textbf{P07} & \textbf{P08} & \textbf{P09} \\
    \midrule
    Human--Score & \cellcolor{brandbg}\textbf{70.8} & 59.9 & 91.0 & 65.3 & 69.4 & 73.6 & 63.6 & 71.5 & 62.0 & 78.9 \\
    Human--Human & \cellcolor{brandbg}\textbf{72.7} & 65.4 & 88.3 & 69.4 & 70.0 & 62.8 & 59.4 & 79.2 & 85.8 & 78.9 \\
    \bottomrule
  \end{tabular}%
  }
\end{table}

\textbf{FrontierCutBench scores agree with human preferences on 70.8\% of comparisons}, averaging equally across tasks, compared with 72.7\% agreement between raters (Table~\ref{tab:human_agreement}). Human--Score agreement matches or exceeds the human reference in Human Matting (P02), Interview Fine Cut (P05), Music-Beat Editing (P06), and Document-to-Video (P09).

Long-Form Summary (P08) shows the largest gap (62.0\% versus 85.8\%), reflecting the difficulty of auditing content omissions and source-level factual faithfulness across hour-long narratives without side-by-side verification against the full original film.
\FloatBarrier

\section{Related Work}
\label{sec:related_work}

\begin{table}[!htb]
  \caption{Comparison of FrontierCutBench with representative video editing and video creation benchmarks. \yes: fully supported; \partialyes: partially supported or narrow scope; \no: not supported. Prior suites excel on individual facets, such as short pixel edits, audio-aware clip tracks, long-form narrative cutting, or standalone programmatic animation, whereas FrontierCutBench unifies short-to-long multimodal video, native audio, Code2Video synthesis, editable project delivery, a determinacy-tiered task design, and a multi-level evaluation protocol.}
  \label{tab:related_work}
  \centering
  \resizebox{\linewidth}{!}{%
  \begin{tabular}{@{}l c c c c c c c@{}}
    \toprule
    \textbf{Benchmark} & \textbf{Scale} & \textbf{Duration} & \textbf{Audio \& Video} & \textbf{Code2Video} & \textbf{Editable Output} & \textbf{Tiered Design} & \textbf{Multi-Level Protocol} \\
    \midrule
    \multicolumn{8}{@{}l}{\textit{\textcolor{gray}{Pixel-Space \& Instruction-Guided Video Editing}}} \\
    LOVEU-TGVE~\cite{wu2023tgve} & 76 clips & Short & \no & \no & \no & \no & \no \\
    VEditBench~\cite{wu2025veditbench} & 420 clips & Short & \no & \no & \no & \no & \no \\
    FiVE~\cite{li2025five} & 100 clips & Short & \no & \no & \no & \no & \no \\
    VACE-Bench~\cite{jiang2025vace} & 480 tasks & Short & \no & \no & \no & \no & \no \\
    VIE-Bench~\cite{mou2025instructx} & 140 tasks & Short & \no & \no & \no & \no & \no \\
    OpenVE-Bench~\cite{he2025openve} & 431 tasks & Short & \no & \no & \no & \no & \no \\
    IVEBench~\cite{chen2026ivebench} & 600 videos & Short--Med & \no & \no & \no & \no & \partialyes \\
    V2V-Bench~\cite{liu2026v2vbench} & 11 axes & Short & \no & \no & \no & \no & \no \\
    OmniEdit-Bench~\cite{miao2026omniedit} & 790 tasks & Short--Med & \yes & \no & \no & \no & \partialyes \\
    ViTeX-Bench~\cite{chen2026vitexbench} & 157 clips & Short & \no & \no & \no & \no & \no \\
    \midrule
    \multicolumn{8}{@{}l}{\textit{\textcolor{gray}{Timeline Comprehension \& Agentic Footage Editing}}} \\
    VEBench~\cite{deng2026vebench} & 3.9K videos & Short \& Long & \yes & \no & \no & \no & \no \\
    Timeline-Bench~\cite{gupta2026timelinebench} & 56 tasks & Long & \yes & \no & \no & \no & \partialyes \\
    Director Arena~\cite{unipat2026directorarena} & 2 tracks (Vlog/Script) & Short \& Long & \yes & \yes & \partialyes & \no & \no \\
    \midrule
    \multicolumn{8}{@{}l}{\textit{\textcolor{gray}{Programmatic Code2Video \& Document-to-Video Creation}}} \\
    Code2Video~\cite{chen2025code2video} & Lectures & Prompt & \partialyes & \yes & \yes & \no & \no \\
    Paper2Video~\cite{zhu2025paper2video} & Papers & Document & \partialyes & \yes & \partialyes & \no & \no \\
    Code2Video-Compass~\cite{chen2026code2videocompass} & 2.1K tasks & Short / Prompt & \partialyes & \yes & \yes & \no & \partialyes \\
    MotionGraphicsBench~\cite{ma2026motiongraphicsbench} & SVG tasks & Short / SVG & \no & \yes & \yes & \no & \partialyes \\
    \midrule
    \rowcolor{brandbg}
    \textbf{FrontierCutBench (Ours)} & \textbf{225 tasks (9 cats.)} & \textbf{Short \& Long} & \yes & \yes & \yes & \yes & \yes \\
    \bottomrule
  \end{tabular}%
  }
\end{table}

\paragraph{Video editing and creation benchmarks.}
Existing benchmarks for video editing cluster into three largely separate traditions. The largest tradition grew alongside diffusion and flow-based video generators, focusing on short single-shot appearance modifications (such as object replacement, background swapping, style transfer, camera control, and scene-text editing) over clips lasting only a few seconds~\cite{wu2023tgve,wu2025veditbench,li2025five,jiang2025vace,mou2025instructx,he2025openve,chen2026ivebench,liu2026v2vbench,chen2026vitexbench}. Closely aligned with general video-generation suites~\cite{huang2024vbench,huang2024vbenchpp,liu2024evalcrafter,he2024videoscore}, these benchmarks primarily measure frame-level visual fidelity, edit locality, and prompt compliance; only the most recent instruction-editing suites incorporate audio-conditioned or reasoning-intensive tracks~\cite{miao2026omniedit}, and even those remain scoped to short pixel-space transformations rather than multi-minute timeline production. A second tradition targets structural editing primitives and real-world footage workflows. Classical vision benchmarks decompose editing into isolated subproblems, including shot-boundary detection~\cite{zhu2023autoshot}, highlight localization~\cite{lei2021qvhighlights}, video summarization~\cite{gygli2014summe,song2015tvsum}, matting~\cite{lin2021videomatte}, and chapter segmentation~\cite{yang2023vidchapters}, without requiring agents to render finished media. More recently, workflow-oriented suites evaluate multimodal models on editing-technique comprehension and operation simulation~\cite{deng2026vebench}, assess autonomous agents on multi-shot raw-footage assembly with human-calibrated pass/fail verification~\cite{gupta2026timelinebench}, or rank agentic vlog editing and script-to-video generation through blind pairwise expert Elo arenas~\cite{unipat2026directorarena}. A third, emerging tradition treats video creation as programmatic synthesis, benchmarking code-driven educational animations, vector motion graphics, and paper-to-video explainers~\cite{chen2025code2video,zhu2025paper2video,chen2026code2videocompass,ma2026motiongraphicsbench}. As contrasted in Table~\ref{tab:related_work}, prior suites evaluate isolated segments of the production pipeline under homogeneous grading schemes. FrontierCutBench instead spans everyday timeline cutting, pixel-exact post-production, and frontier Code2Video synthesis in one end-to-end testbed, pairing continuous diagnostic scoring with a three-tier evaluation design stratified by ground-truth determinacy.

\paragraph{Automated video editing and programmatic synthesis.}
Computational approaches to video production reflect three complementary technical paradigms. First, script- and audio-driven editing systems leverage speech transcription~\cite{radford2023whisper}, semantic text alignment, and musical beat structure to automate footage selection, talking-head trimming, and rhythmic pacing~\cite{truong2016quickcut,wang2019writeavideo,fried2019talkinghead,zhang2025mvaa}. Second, neural post-production models address frame- and pixel-level manipulation, spanning temporally coherent human matting and segmentation~\cite{lin2022rvm,ravi2024sam2,yang2025matanyone}, video super-resolution, restoration, and inpainting~\cite{chan2022basicvsrpp,chan2022realbasicvsr,zhou2023propainter,liang2024vrt}, and zero-shot or unified video-to-video diffusion editing~\cite{wu2023tuneavideo,qi2023fatezero,geyer2024tokenflow,cheng2024insv2v,ku2024anyv2v,polyak2024moviegen}. Third, programmatic authoring systems compile structured documents, vector assets, and motion intents into executable animation code~\cite{tseng2024keyframer,liu2025logomotion,chen2025code2video,shi2025presentagent}, yielding exact typographic legibility and post-hoc editability that pixel diffusion alone struggles to guarantee. Rather than prescribing a fixed editing pipeline, FrontierCutBench evaluates whether autonomous agents can orchestrate timeline cutting, signal-level tools, and programmatic rendering end to end according to task demands.

\paragraph{Long-video perception and multimodal tool-using agents.}
End-to-end editing over raw recordings depends critically on long-horizon video perception and reliable multi-step tool execution. Large-scale video corpora and long-context understanding benchmarks covering egocentric streams, feature films, multi-shot narratives, multi-camera recordings, and hour-long footage~\cite{carletta2006ami,delatorre2008cmummac,caba2015activitynet,huang2020movienet,grauman2022ego4d,han2024shot2story,li2024mvbench,liu2024tempcompass,wu2024longvideobench,zhou2024mlvu,wang2024lvbench,fu2025videomme} have spurred iterative retrieval agents that selectively search timelines for salient evidence~\cite{fan2024videoagent,wang2024videoagent,ma2024drvideo}. Editing raises the bar substantially: perceptual inaccuracies propagate directly into truncated actions, audio--visual desynchronization, or corrupted renders. Concurrently, agent frameworks built around interleaved reasoning, tool calling, and executable code actions~\cite{yao2023react,schick2023toolformer,wang2024codeact}, originally benchmarked on software engineering and computer-use environments~\cite{jimenez2024swebench,xie2024osworld,koh2024visualwebarena,wang2025openhands}, have been extended to multimodal creative domains, including 3D scene authoring~\cite{gu2025blendergym,tang2026bvb,wang2026cinerecon,lin2026frontier3dbench} and multi-agent video production~\cite{wang2024lave,lin2024videodirectorgpt,zhuang2024vlogger,yuan2024mora,li2024animdirector,xu2025filmagent,wu2025movieagent}. Assessing such open-ended multimodal outputs also draws on model-based judging methodologies~\cite{zheng2023llmasjudge,chen2024mllmasjudge}; to curb hallucination and score inflation, FrontierCutBench anchors judgment in objective signal measurements~\cite{wang2004ssim}, explicit defect taxonomies, and rank-order validation against human editors~\cite{kendall1945rank,spearman1904proof}.

\section{Conclusion}
\label{sec:conclusion}

We introduced \textbf{FrontierCutBench}, an end-to-end benchmark of 225 real-world tasks across 9 categories that evaluates autonomous agents across everyday post-production alongside frontier Code2Video and programmatic video creation. Structured into three tiers of ground-truth determinacy (Deterministic L1, Reference-Guided L2, and Open-Ended L3), FrontierCutBench pairs executable video deliverables with matched programmatic metrics, reference-anchored defect deductions, and evidence-grounded editorial rubrics, enabling rigorous diagnosis across long-video understanding, coding, multimodal processing, and tool execution.

Across 13 evaluated systems, end-to-end video production remains a formidable frontier: no system reaches 60/100 overall. Manus~2.0 takes first place overall, followed closely by GPT-6.3-astra and Gemini~4~Neon in the leading tier, exposing distinct strengths across creative editorial fluency (L2/L3), exact pixel and programmatic precision (L1/P04), and balanced cross-tier execution. While frontier agents show strong promise on structured programmatic synthesis, long-video temporal grounding, pixel-accurate matting and restoration, audiovisual rhythm synchronization, and sustained narrative fidelity remain decisive bottlenecks. By providing a unified, real-world production testbed and a transparent diagnostic protocol, FrontierCutBench lays a foundation for developing autonomous agents capable of reliable, broadcast-quality video creation.

\par\FloatBarrier

\bibliographystyle{plainnat}
\begingroup
\renewcommand{\bibfont}{\fontsize{8.5}{10}\selectfont}
\setlength{\bibsep}{0pt plus 0.2pt}
\bibliography{frontiercutbench}
\endgroup

\clearpage
\appendix

\section{Evaluation Design and Category Scoring Formulations}
\label{app:scoring}

This appendix summarizes the conceptual scoring principles for each task category corresponding to Section~\ref{sec:evaluation}. All task scores lie in $[0, 100]$. Before grading, every submission passes automated media-integrity and task-compliance verification (valid video/audio decoding, genuine editable project reconstruction for P04, and intact preservation of the target music track for P06); non-compliant, timed-out, or refused tasks receive $0$. Across L2 and L3, blinded audiovisual review maps six discrete rubric tiers to normalized scores in $[0,1]$ and deducts severity-weighted penalties for independent, timestamped defects, charging each root cause once to prevent double-counting.

\subsection{Level 1: Deterministic Tasks (P01--P03)}
\label{app:l1_scoring}

\paragraph{P01: Event Extraction.}
Submitted videos are aligned temporally against the unedited long source via visual and audio cross-correlation. Each annotated event receives credit only when its full narrative arc (setup, core action, and outcome) appears contiguously, averaged into $\bar{c}_{\text{event}} \in [0,1]$. This is multiplied by focus precision $P_{\text{focus}}$ (rewarding concise coverage of true live events while penalizing extraneous footage and broadcast replays) and original audio retention $A_{\text{orig}}$ (Eq.~\ref{eq:l1_t01}).

\paragraph{P02: Human Matting.}
Valid green-screen renders are compared frame-by-frame against verified foreground alpha masks and source RGB pixels. Geometric accuracy $G_{\text{mask}}$ jointly enforces both whole-body overlap ($\text{IoU}_{\text{subj}}$) and fine boundary-band precision ($\text{IoU}_{\text{edge}}$, capturing hair, hands, and interior gaps), coupled with rendering quality $Q_{\text{matte}}$ covering temporal mask stability, foreground color fidelity, and chroma background purity (Eq.~\ref{eq:l1_t02}).

\paragraph{P03: Video Restoration.}
Faults are grouped into five reversible corruption families (color shifts, geometric distortion, orientation flips, frame-order swaps, and cadence glitches). Net restoration gain $G_{\text{net}}$ aggregates per-family error reduction weighted by damaged pixel volume, paired with lag-aligned audio fidelity $A_{\text{audio}}$ and clean-region preservation $P_{\text{clean}}$ penalizing collateral regression over undamaged frames (Eq.~\ref{eq:l1_t03}).

\subsection{Level 2: Reference-Guided Tasks (P04--P06)}
\label{app:l2_scoring}

\paragraph{P04: Motion Replication.}
Following offline re-rendering verification of the independent editable project, evaluation combines two complementary views: a programmatic score $M \in [0,100]$ measuring scene-level visual layout and dynamic motion alignment against the reference video, and a blinded review score $O \in [0,100]$ reflecting perceptual completeness after deducting independent audiovisual or timing defects. The two terms are coupled via a weighted harmonic mean (with balance weight $\alpha \in (0,1)$) so neither programmatic similarity nor surface visual polish can compensate for severe failures in the other, minus a freeze penalty $\Delta_{\text{freeze}} \ge 0$ for sustained playback stalls during active reference motion:
\begin{equation}
  S_{\text{P04}} = \operatorname{clip}_{[0,100]}\!\left(\frac{M \cdot O}{\alpha M + (1 - \alpha) O} - \Delta_{\text{freeze}}\right).
  \label{eq:app_t04}
\end{equation}

\paragraph{P05: Interview Fine Cut.}
Blinded audiovisual review verifies speaker claim coverage across all three thematic chapters ($\bar{c}_1, \bar{c}_2, \bar{c}_3 \in [0,1]$) alongside independent editorial defects (untrimmed fillers, abrupt audio cuts, missing or inaccurate question cards, and out-of-range duration). The task score combines balanced cross-chapter coverage with deduction-adjusted craft quality and semantic faithfulness:
\begin{equation}
  S_{\text{P05}} = 100 \cdot C_{\text{faith}} \cdot \bar{c}_{\text{bal}}(\bar{c}_1, \bar{c}_2, \bar{c}_3) \cdot \max\!\left(0,\, 1 - \frac{\Delta_{\text{ded}}}{100}\right),
  \label{eq:app_t05}
\end{equation}
where $\bar{c}_{\text{bal}} \in [0,1]$ rewards balanced coverage across all three chapters rather than omitting any topic, and $C_{\text{faith}} \in [0,1]$ penalizes edits that distort a speaker's original intent.

\paragraph{P06: Music-Beat Editing.}
Programmatic audio cross-correlation first confirms continuous, unshifted preservation of the provided music track. Compliant edits are then audited against multi-expert consensus beat, phrase, and rest cues: independent rhythmic defects apply multiplicative survival factors $\sigma(\text{sev}_i) \in (0,1)$ according to severity, followed by subtraction of independent technical defects $\Delta_{\text{tech}}$:
\begin{equation}
  S_{\text{P06}} = \max\!\left(0,\; 100 \prod_{i \in \mathcal{I}_{\text{rhythm}}} \sigma(\text{sev}_i) - \Delta_{\text{tech}}\right).
  \label{eq:app_t06}
\end{equation}

\subsection{Level 3: Open-Ended Tasks (P07--P09)}
\label{app:l3_scoring}

\paragraph{P07: Multi-Camera Directing.}
Programmatic signal checks measure continuous program-audio retention ($A_{\text{audio}}$), cross-camera audiovisual synchronization ($A_{\text{sync}}$), and speaker-visibility traces, scaling a blinded editorial directing score $R_{\text{dir}}$ (motivated angle switches, action/reaction coverage, and spatial continuity) minus independent technical penalties:
\begin{equation}
  S_{\text{P07}} = \operatorname{clip}_{[0,100]}\!\Bigl(100 \cdot R_{\text{dir}} \cdot \min(A_{\text{sync}}, A_{\text{audio}}) - \Delta_{\text{tech}}\Bigr).
  \label{eq:app_t07}
\end{equation}

\paragraph{P08: Long-Form Summary.}
A two-stage blinded audit assesses four narrative elements (orientation, causal mechanism, supporting evidence, and resolution), first from standalone viewer comprehension and then verified against source timestamps. Narrative clarity $\bar{u}$ is jointly coupled with source faithfulness $F_{\text{src}}$ and editorial delivery quality $Q_{\text{del}}$ (coherence, readability, and audio smoothness), minus independent technical and duration penalties:
\begin{equation}
  S_{\text{P08}} = \operatorname{clip}_{[0,100]}\!\Bigl(100 \cdot \min(\bar{u}, F_{\text{src}}) \cdot Q_{\text{del}} - \Delta_{\text{tech}} - \Delta_{\text{dur}}\Bigr).
  \label{eq:app_t08}
\end{equation}

\paragraph{P09: Document-to-Video Creation.}
Both research-paper and product-brief profiles evaluate core factual accuracy and visual demonstration quality ($R_{\text{core}}$), multiplied by communicative and visual-layout readability ($Q_{\text{vis}}$) audited across sampled temporal windows, minus independent technical and duration deductions:
\begin{equation}
  S_{\text{P09}} = \operatorname{clip}_{[0,100]}\!\Bigl(100 \cdot R_{\text{core}} \cdot Q_{\text{vis}} - \Delta_{\text{tech}} - \Delta_{\text{dur}}\Bigr).
  \label{eq:app_t09}
\end{equation}

\subsection{Monotonicity Verification on Controlled Inputs}
\label{app:controls}

Before full evaluation, each category's evaluator is validated on synthetic control progressions ranging from clean reference targets through graded perturbations to unmodified or invalid baselines. Across all nine categories, scores decrease strictly monotonically with defect severity, for example from $100$ on clean reference masks and masters down through progressively eroded mattes (P02), partially repaired fault families (P03), and unedited source baselines ($0$), confirming consistent, non-degenerate grading behavior.

\section{Task Taxonomy and Corpus Overview}
\label{app:corpus}

Table~\ref{tab:corpus_overview} summarizes the domain diversity, sub-task breakdown, typical source and target durations, and deliverable formats across all 225 tasks in FrontierCutBench. Source assets combine open-license corpora, publicly available real-world recordings, and author-constructed material, with recordings from the same match, film, lecture series, or music track isolated to prevent cross-task leakage.

\begin{table}[!htb]
  \caption{Detailed domain coverage, media scales, and deliverable specifications across the 9 categories of FrontierCutBench (225 tasks total).}
  \label{tab:corpus_overview}
  \centering
  \scriptsize
  \begin{tabularx}{\linewidth}{@{}l r >{\raggedright\arraybackslash}p{0.27\linewidth} >{\raggedright\arraybackslash}p{0.19\linewidth} >{\raggedright\arraybackslash}X@{}}
    \toprule
    \textbf{Category} & \textbf{Tasks} & \textbf{Sub-domains Covered} & \textbf{Input Scale} & \textbf{Target Deliverable} \\
    \midrule
    P01 Event Extraction & 30 & Sports, stage ceremonies, university lectures, cooking, street activities & Single video, 20--90\,min & Chronological 16:9 highlight reel with original synchronized audio; replays excluded. \\
    P02 Human Matting & 30 & Seated/standing, walking, ballet, upper-body, squatting with props & Single video, 1--2\,min & Foreground subject isolated on pure chroma green (\texttt{\#00FF00}); original resolution, FPS, and audio. \\
    P03 Video Restoration & 30 & Lectures, interviews, urban walks, documentaries, sports & Single video, 5--12\,min (6--10 local faults) & Restored video matching exact source duration, resolution, FPS, and audio without collateral loss. \\
    \midrule
    P04 Motion Replication & 30 & Brand promos, UI demos, data explainers, kinetic typography, abstract & Reference 20--84\,s + 50--140 SVG/PNG assets & Rendered replica matching duration/aspect ratio + independent editable project for offline re-rendering. \\
    P05 Interview Fine Cut & 30 & Biography, science/tech, business, culture, multi-guest interviews & Single interview, 30\,min--4\,h & 5--8\,min three-chapter highlight with concise question cards and original speaker voice. \\
    P06 Music-Beat Editing & 30 & Travel, dance/sports, urban life, food/product, traditional crafts & 8--20 raw clips + original music WAV & Cut matching exact music track length, aligning transitions and in-shot motion to beats and phrases. \\
    \midrule
    P07 Multi-Cam Directing & 15 & Round-table meetings (8), concerts/rehearsals (4), cooking demos (3) & 3--5 synced cams + continuous audio & Continuous multi-camera cut matching program audio length with motivated switching and A/V sync. \\
    P08 Long-Form Summary & 15 & Fiction films (5), visual-driven films (2), documentaries (5), lectures (3) & Single video, 45--180\,min & 1.5--10\,min narrative summary preserving causal links, source footage, audio, and optional captions. \\
    P09 Document-to-Video & 15 & Scientific papers (7), product/service briefs (8) & Research PDF or brief + 2--4 SVGs & Visual explainer (150--180\,s for papers; 45--60\,s for briefs), silent or instrumental BGM, no voiceover. \\
    \bottomrule
  \end{tabularx}
\end{table}

Evaluation code is released under Apache-2.0, while the full 225-task media archive is hosted behind gated access strictly for non-commercial research and benchmarking; all third-party video, audio, and document assets retain their respective original licenses and attribution, and any asset will be promptly removed upon rightsholder request. Alongside the gated archive, we release a 9-task open-license sample suite (one representative task per category) with complete input media, task instructions, and standalone verification scripts to facilitate reproducible onboarding and local testing.

\section{Experimental Protocols and Detailed Metrics}
\label{app:protocols}

\subsection{Execution Environments, Reliability, and Judge Independence}
\label{app:runtime}

All 13 systems are evaluated across the full 225-task suite under identical public task instructions and read-only source media. Private ground truth, reference contracts, transcripts, beat annotations, and evaluation rubrics are inaccessible during execution. Across all primary leaderboards and category means, tasks where a system explicitly refuses execution, times out, exits with an error, or fails to produce a valid decodable video are uniformly scored~0.

\paragraph{Isolated coding-agent environments.}
The ten CLI coding agents execute inside isolated Linux containers equipped with standard open-source media and scientific libraries (Ubuntu~24.04, FFmpeg/FFprobe, Python, OpenCV, NumPy/SciPy, Pillow, and headless rendering utilities) under standardized CPU, memory, and per-task wall-clock budgets. General internet access is disabled, and API calls route through a controlled gateway with automatic retry on transient transport errors. Each coding model runs in its official native harness at its \textbf{highest supported reasoning effort} (\texttt{max}, or \texttt{xhigh} for Gemini~4~Neon in Antigravity), except Claude Opus~5.5, which runs at \texttt{high} effort across all tasks because \texttt{max} effort incurs excessive reasoning latency and frequent task timeouts: Codex (GPT-6.3-astra, GPT-6.2-astra, GPT-6.2-sol), Antigravity (Gemini~4~Neon), Claude Code (Claude Opus~5.5), ZCode (GLM-5.4), DSH (DeepSeek-v4.1-Flash), Kimi CLI (Kimi-K3.1-Pro), Qwen Code (Qwen4-Max), and CodeBuddy (Hunyuan-4).

\paragraph{Commercial native applications.}
Manus~2.0, ChatCut, and CapCut EditPilot run in their respective commercial native applications (\textit{Native App}) on identical public inputs and briefs. Every delivered video from all 13 systems undergoes identical automated validation (\texttt{ffprobe} stream inspection and a full \texttt{ffmpeg} decode check) prior to scoring.

\paragraph{Blinded judge independence and self-preference check.}
All L2 and L3 audiovisual audits invoke Gemini~4~Neon at medium thinking effort with structured JSON output. Model and system identifiers are strictly stripped from all prompts, filenames, and media containers, and judge inputs are cached by content hash for deterministic replay. Because Gemini~4~Neon (\texttt{xhigh}) is also among the evaluated agents, we inspect potential judge self-preference by comparing its standing on purely programmatic L1 tasks (P01--P03, zero VLM judge) against VLM-assisted L2 and L3 tiers: Gemini~4~Neon ranks second on L1 (49.57, between GPT-6.3-astra's 51.94 and Manus~2.0's 48.71), closely mirroring its L2 (63.98, rank~2) and L3 (54.06, rank~3) positions with no anomalous VLM-tier inflation.

\subsection{Tier Summary, Delivery Reliability, and Cost Accounting}
\label{app:cost}

Table~\ref{tab:cost_summary} reports tier-level averages (L1, L2, L3), valid delivery counts ($n/225$), the 9-category macro-average (Eq.~\ref{eq:overall}) with 95\% task-bootstrap confidence intervals, and mean cost per task (USD) across all 13 systems. All timeouts, refusals, and execution failures are retained as~0 in the primary macro-average so that execution reliability under fixed runtime budgets is reflected directly in the score.

For uniform reproducibility across heterogeneous API logs, mean per-task cost for the ten CLI agents is computed as
$\bar{C} = (\bar{T}_{\text{in,uncached}} \cdot p_{\text{in}} + \bar{T}_{\text{in,cached}} \cdot p_{\text{cache}} + \bar{T}_{\text{out}} \cdot p_{\text{out}}) / 10^6$
using each provider's published standard API rates (USD per 1M tokens, listed in Table~\ref{tab:cost_summary}; CNY-denominated Hunyuan-4 rates of CNY~6.00 / 0.30 / 18.00 converted at 7.20 CNY/USD, and DeepSeek-v4.1-Flash priced at standard peak rates). For the three commercial native apps without per-token logs, retail subscription/credit billing is not plotted on the API-cost axis in Figure~\ref{fig:cost} (where they appear as horizontal score reference lines); for transparency, Table~\ref{tab:cost_summary} reports their actual billed expenditure across the 225-task run: Manus~2.0 (\$3,402.30 total, \$15.12/task), ChatCut (\$253.13 total, \$1.13/task), and CapCut EditPilot (\$31.53 total, \$0.14/task). Reported costs cover generation usage only and exclude judging and compute infrastructure.

The 95\% task-bootstrap confidence intervals in Figure~\ref{fig:cost} and Table~\ref{tab:cost_summary} are computed by jointly resampling task identities with replacement within each category (30 tasks per L1/L2 category and 15 per L3 category) over 20,000 bootstrap replicates (seed~42), preserving the exact 9-category macro-average weighting of Eq.~\ref{eq:overall}.

\begin{table}[!htb]
  \caption{Detailed tier averages, valid deliveries ($n/225$), 9-category macro-average with 95\% task-bootstrap confidence intervals, official standard API rates (USD per 1M uncached input / cache read / output tokens) or actual commercial billing, mean total tokens, and mean cost per task (USD) across all 13 systems.}
  \label{tab:cost_summary}
  \centering
  \resizebox{\linewidth}{!}{%
  \begin{tabular}{@{}l|ccc|c|c|ccc@{}}
    \toprule
    \textbf{System} & \textbf{L1} & \textbf{L2} & \textbf{L3} & \textbf{Valid} & \textbf{Macro-9 (95\% CI)} & \textbf{Rates (\$/1M or Billed)} & \textbf{Total Tok.} & \textbf{Cost / Task} \\
    \midrule
    Manus 2.0 & 48.71 & \textbf{65.26} & \textbf{56.48} & 225/225 & \textbf{56.82} {\scriptsize[54.96, 58.64]} & Billed (\$3,402.30 / 225) & -- & \$15.12 \\
    GPT-6.3-astra & \textbf{51.94} & 63.94 & 54.49 & 225/225 & 56.79 {\scriptsize[54.67, 58.87]} & 8.00 / 0.40 / 40.00 & 6.45M & \$10.34 \\
    Gemini 4 Neon & 49.57 & 63.98 & 54.06 & 213/225 & 55.87 {\scriptsize[53.54, 58.13]} & 3.00 / 0.15 / 15.00 & 11.80M & \$5.43 \\
    GPT-6.2-astra & 39.99 & 52.09 & 53.14 & 225/225 & 48.41 {\scriptsize[46.06, 50.72]} & 8.00 / 0.40 / 40.00 & 4.42M & \$7.86 \\
    Claude Opus 5.5 & 35.42 & 55.62 & 50.37 & 221/225 & 47.14 {\scriptsize[45.05, 49.12]} & 4.00 / 0.20 / 20.00 & 6.09M & \$2.96 \\
    GPT-6.2-sol & 35.80 & 51.30 & 53.67 & 225/225 & 46.92 {\scriptsize[44.67, 49.18]} & 2.00 / 0.10 / 10.00 & 5.12M & \$2.34 \\
    GLM-5.4 & 27.97 & 48.01 & 45.48 & 225/225 & 40.49 {\scriptsize[38.51, 42.43]} & 1.40 / 0.26 / 4.40 & 18.43M & \$6.77 \\
    Kimi-K3.1-Pro & 28.78 & 46.10 & 46.47 & 225/225 & 40.45 {\scriptsize[38.59, 42.30]} & 2.00 / 0.20 / 10.00 & 9.20M & \$3.20 \\
    Qwen4-Max & 26.75 & 47.61 & 44.34 & 225/225 & 39.57 {\scriptsize[37.76, 41.36]} & 1.50 / 0.075 / 4.50 & 14.44M & \$2.16 \\
    DeepSeek-v4.1-Flash & 25.42 & 44.45 & 44.86 & 225/225 & 38.24 {\scriptsize[36.32, 40.16]} & 0.30 / 0.006 / 1.20 & 27.83M & \$0.52 \\
    Hunyuan-4 & 18.56 & 42.58 & 36.92 & 224/225 & 32.69 {\scriptsize[30.89, 34.49]} & 0.83 / 0.042 / 2.50 & 15.10M & \$1.61 \\
    ChatCut & 16.88 & 43.15 & 37.41 & 225/225 & 32.48 {\scriptsize[30.63, 34.33]} & Billed (\$253.13 / 225) & -- & \$1.13 \\
    CapCut EditPilot & 1.35 & 0.88 & 9.87 & 178/225 & 4.03 {\scriptsize[2.90, 5.27]} & Billed (\$31.53 / 225) & -- & \$0.14 \\
    \bottomrule
  \end{tabular}%
  }
\end{table}

\subsection{Human-Evaluation Protocol}
\label{app:human_eval}

\paragraph{Design and randomization.}
Seven raters independently ranked anonymous three-way candidate triplets across all nine task categories. Tasks were sampled by category and subtype without consulting scores, balancing candidate and system-pair exposure across systems with playable submissions. All raters assigned to a given task evaluated the same three candidates; the interface stripped system identities and scores, randomized task order, and independently permuted candidate positions per rater and task.

\paragraph{Viewing setup.}
Raters inspected the task brief alongside the anonymous candidate videos. For tasks requiring direct reference comparison, raters were additionally provided with the corresponding reference media (specifically, the damaged input video for P03 restoration and the target reference video for P04 motion replication). In total, the study evaluates 78 tasks (234 submissions and 212 rankings) across all nine categories.

\paragraph{Pairwise agreement.}
For a pair of edits with distinct scores on task $t$, let $n$ be the number of raters and $k$ the number preferring the higher-scoring edit. The two agreement rates for this pair are
\begin{equation}
 A_{\mathrm{HS}}=\frac{k}{n},\qquad
 A_{\mathrm{HH}}=\frac{\binom{k}{2}+\binom{n-k}{2}}{\binom{n}{2}}.
\end{equation}
The numerator of $A_{\mathrm{HH}}$ counts rater pairs that prefer the same edit. We average each rate over untied pairs within each task, then equally over eligible tasks.

\clearpage
\section{Qualitative Results across Nine Task Families}
\label{app:visuals}
\begin{figure}[H]
  \centering
  \includegraphics[width=\linewidth,height=.74\textheight,keepaspectratio]{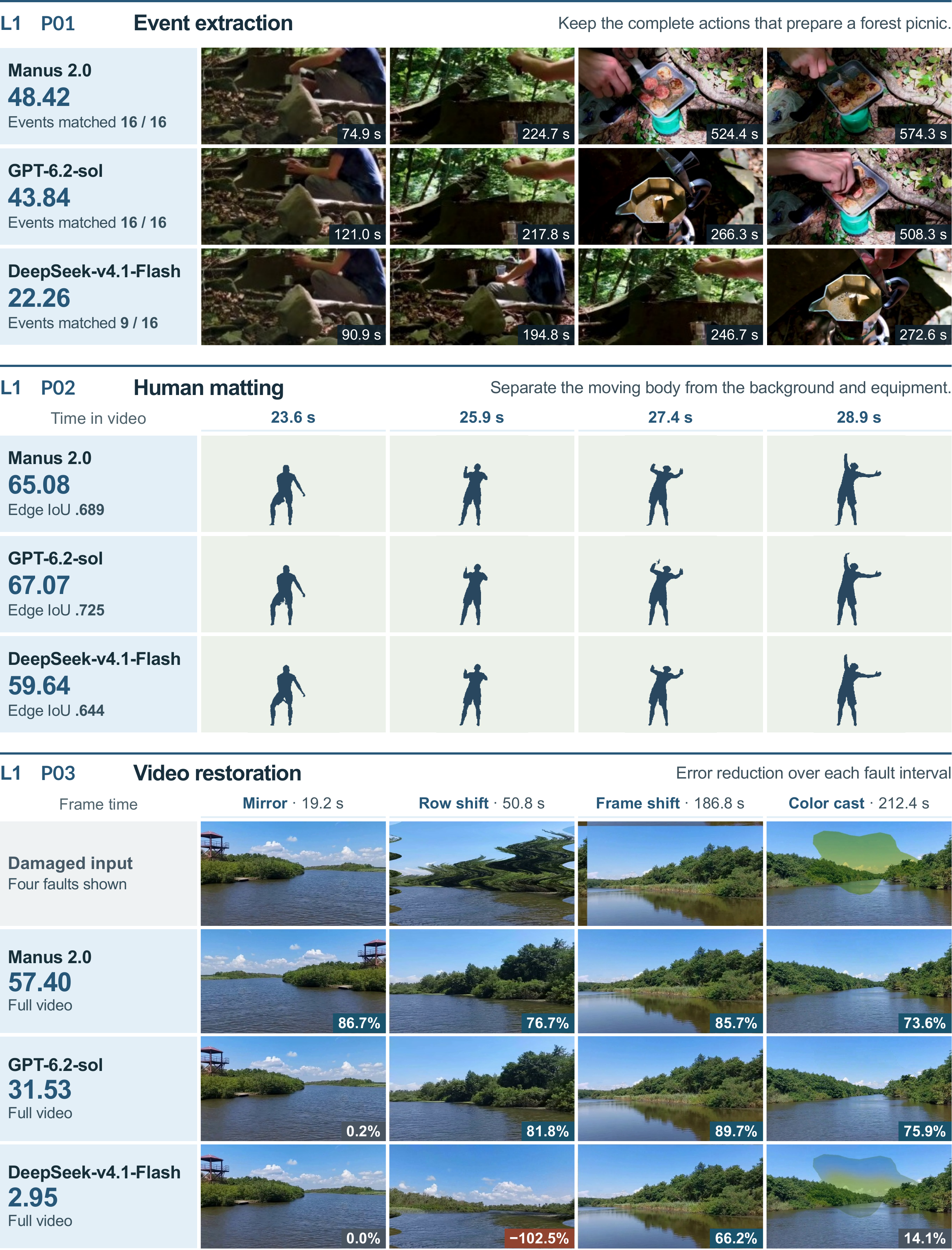}
  \caption{P01--P03. Read each row left to right. Numbers under the system names give whole-video scores. The first two edits match all 16 picnic events, with 15 and 14 reaching 0.8 credit. DeepSeek matches nine. P02 shows foreground masks derived from the green-screen outputs and reports three-pixel boundary IoU. P03 compares the damaged input with three restorations at the same timestamps. Negative values indicate higher error after processing.}
  \label{fig:more_visuals}
\end{figure}
{\footnotesize\noindent Frame credits. \href{https://commons.wikimedia.org/wiki/File:Forest_walking_and_outdoor_cooking_slovenia.webm}{P01, Snicel 69} (\href{https://creativecommons.org/licenses/by/3.0/}{CC BY 3.0}). \href{https://commons.wikimedia.org/wiki/File:Paliastomi_Lake_and_Pichori_River_boat_tour._Kolkheti_National_Park,_Georgia._August_2022_02.webm}{P03, Kober, Paliastomi Lake and Pichori River}, frame excerpts and adaptations under \href{https://creativecommons.org/licenses/by-sa/4.0/}{CC BY-SA 4.0}. \href{https://commons.wikimedia.org/wiki/File:Kettlebell_Open_Palm_Clean_and_Press.webm}{P02, Taco Fleur}, masks under \href{https://creativecommons.org/licenses/by-sa/4.0/}{CC BY-SA 4.0}.\par}
\clearpage
\begin{figure}[H]
  \centering
  \includegraphics[width=\linewidth,height=.795\textheight,keepaspectratio]{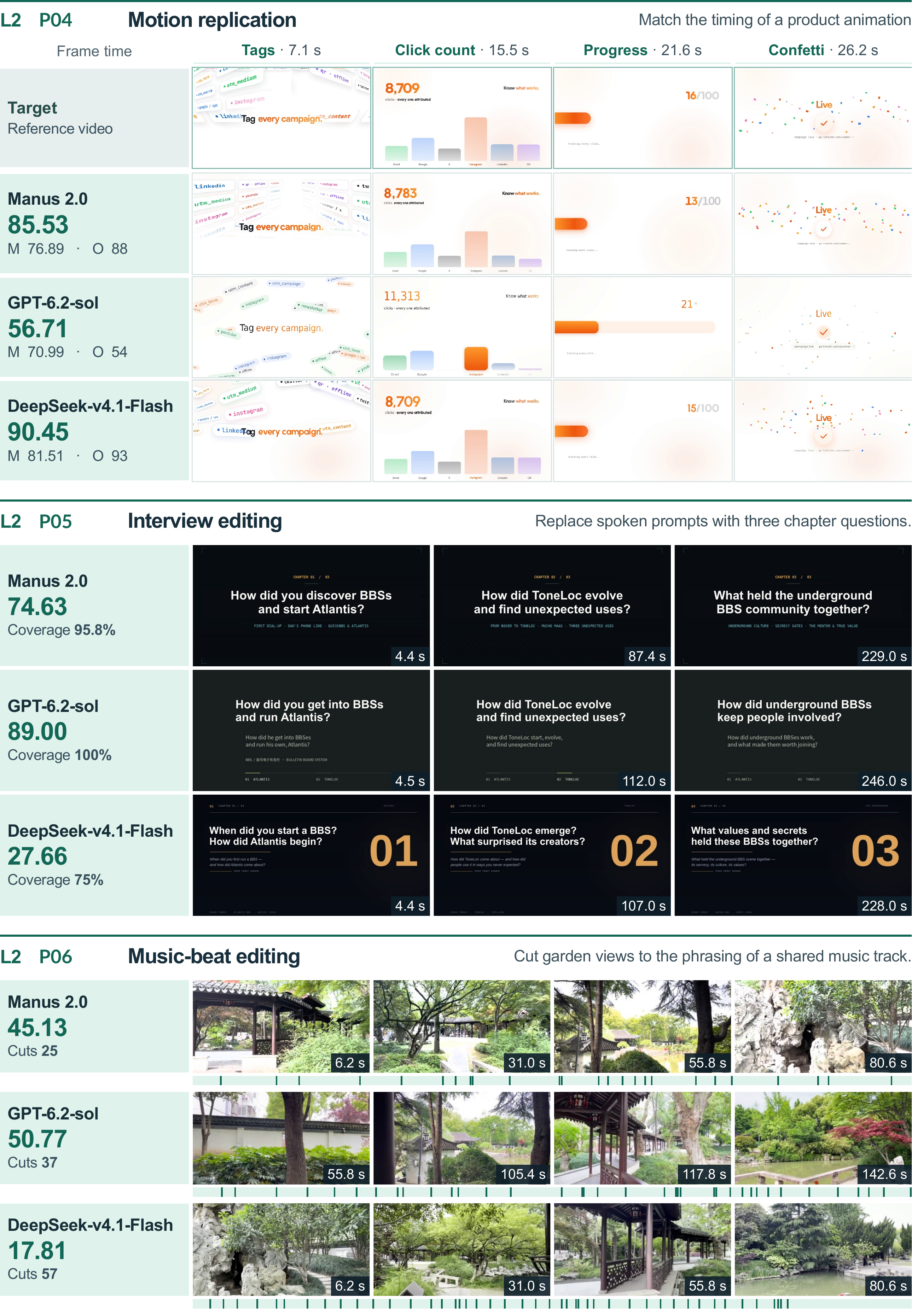}
  \caption{P04--P06. P04 shows the target video above three reproductions at the same four timestamps. Compare the spacing of the tags, the rising bars, the progress counter and the confetti. P05 shows chapter openings with English question summaries overlaid and the portrait inset cropped out. All three edits use three cards, yet coverage of the requested content ranges from 75\% to 100\%. In P06 each tick marks a detected cut across the full 148.8\,s track. The densest edit earns the lowest score.}
  \label{fig:more_visuals2}
\end{figure}
{\footnotesize\noindent Frame credits. P04, \href{https://github.com/smit-vanani/claude-promo-video/blob/4f175c71619eb456fa449cf1a7e26c953c79f8e7/assets/demo.mp4}{LinkUTM demo}, \textcopyright\ 2026 Smit Vanani (\href{https://github.com/smit-vanani/claude-promo-video/blob/4f175c71619eb456fa449cf1a7e26c953c79f8e7/LICENSE}{MIT License}). \href{https://archive.org/details/20040130-bbs-mthreat}{P05, Jason Scott Sadofsky}, interview source (\href{https://creativecommons.org/licenses/by-sa/2.5/}{CC BY-SA 2.5}). \href{https://commons.wikimedia.org/wiki/File:Walking_China_-_Exploring_a_Classic_Chinese_Garden_in_Shanghai_(4K_HDR).webm}{P06, Walking China} (\href{https://creativecommons.org/licenses/by/3.0/}{CC BY 3.0}).\par}
\clearpage
\begin{figure}[H]
  \centering
  \includegraphics[width=\linewidth,height=.795\textheight,keepaspectratio]{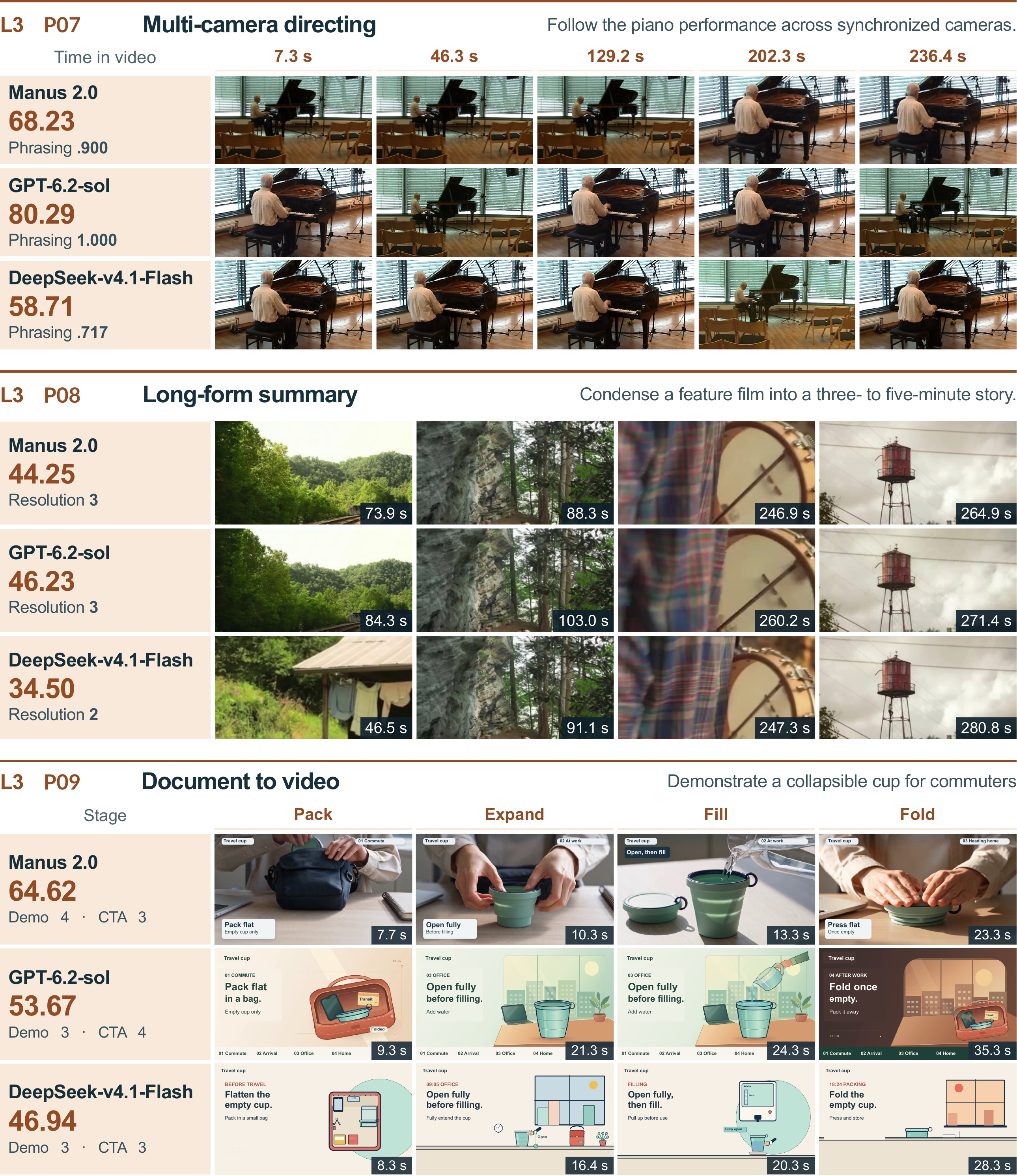}
  \caption{P07--P09. P07 samples the same performance times. P08 follows selected shots from each summary, including the banjo and water tower. The resolution rating measures how well the ending is conveyed. P09 shows four steps with English text overlays. Timestamps follow each submission. Scores use the original videos.}
  \label{fig:more_visuals3}
\end{figure}
{\footnotesize\noindent Frame credits. \href{https://doi.org/10.5281/zenodo.22134130}{P07, A.~R. Jensenius, William Westney at the fourMs Lab} (\href{https://creativecommons.org/licenses/by/4.0/}{CC BY 4.0}). \href{https://archive.org/details/IfIHadWingsToFly}{P08, Kazoo Films, If I Had Wings to Fly} (\href{https://creativecommons.org/licenses/by/3.0/}{CC BY 3.0}). P09, fictional brief.\par}

\end{document}